\pdfoutput=1
\documentclass[letterpaper]{article}
\usepackage[preprint]{aaai2027}
\usepackage[hyphens]{url}
\usepackage{graphicx}
\usepackage{natbib}
\usepackage{caption}
\usepackage{amsmath,amssymb,amsfonts}
\usepackage{booktabs}
\usepackage{multirow}
\usepackage{array}
\usepackage{tikz}

\usetikzlibrary{arrows.meta,positioning,fit,calc}

\newcommand{\method}{ProtoFlowTS}
\newtheorem{proposition}{Proposition}

\title{ProtoFlowTS: Retrieval-Grounded Residual Flow for \\Text-Conditioned Time-Series Generation}

\author{
    Wei Li\textsuperscript{\rm 2}\equalcontrib,
    Jingge Xiao\textsuperscript{\rm 3}\equalcontrib,
    Xiaofan Li\textsuperscript{\rm 1}\corresponding,
    Li Sheng\textsuperscript{\rm 4},
    Meng Li\textsuperscript{\rm 1},
    Haipeng Dai\textsuperscript{\rm 1},
    Guihai Chen\textsuperscript{\rm 1}
}
\affiliations{
    \textsuperscript{\rm 1}State Key Laboratory for Novel Software Technology, Nanjing University\\
    \textsuperscript{\rm 2}School of Computer Engineering and Science, Shanghai University\\
    \textsuperscript{\rm 3}L3S Research Center, Leibniz University Hannover\\
    \textsuperscript{\rm 4}Department of Mathematics, Drexel University\\
    liwei008009@163.com, xiao@L3S.de, xiaofanli@nju.edu.cn\\
    lsheng@math.drexel.edu, meng@nju.edu.cn, haipengdai@nju.edu.cn, gchen@nju.edu.cn
}

\begin{document}

\maketitle

\begin{abstract}
	Generating time series from textual descriptions requires a model to synthesize a realistic signal that follows an underspecified natural-language condition. Existing methods usually learn a direct text-conditioned mapping, which places semantic grounding, multimodal uncertainty, and waveform synthesis inside a single conditional generator. This design offers no explicit mechanism for localizing where generation should start in the empirical distribution of time series, leaving text alignment and distributional fidelity to be balanced implicitly. We propose \method, a three-stage route-retrieve-refine framework to address these issues. The framework first learns a VQ-VAE latent space from time series alone, then constructs a frozen training-only prototype repository, and finally routes each query to semantic prototype families, retrieves a family-aware latent start state, and refines it through residual latent flow. The retrieved prototype is therefore an initialization rather than the final answer, while the learnable flow models the remaining query-specific correction. Experiments on six benchmarks show that \method\ improves the alignment-fidelity trade-off over recent text-conditioned generators of time series. Embedding-space, transfer, and anti-copy analyses further indicate that routing-guided retrieval improves latent-space localization while preserving generation beyond direct memorization.
\end{abstract}

\section{Introduction}
Datasets of time series increasingly contain associated text such as scenario summaries, operator notes, anomaly descriptions, and domain annotations. Prior work has connected time series with language through data-to-text generation \cite{repr2seq}, prompt-based forecasting \cite{promptcast}, textual-intervention-aware forecasting \cite{textcueforecast}, multimodal forecasting with language models \cite{gpt4mts}, and text-conditioned synthesis \cite{verbalts,bridge}. These studies show that natural language can encode high-level temporal semantics such as trend, periodicity, local events, domain context, and instance-level constraints. They also motivate a generative question that is not covered by forecasting or captioning alone: given a textual description, can a model synthesize a plausible time series that follows the text while remaining statistically consistent with observed signals?

Existing methods mainly follow a direct generation paradigm: encode the text, inject the condition into a generative model, and produce the final series or latent representation \cite{texttoecg,timeweaver,verbalts,tedit}. This paradigm shows that language can control time series synthesis, but it entangles three different decisions: which region of the empirical signal distribution is compatible with the text, which concrete waveform should instantiate that region, and how to preserve realistic local dynamics. Because text often specifies high-level properties rather than an exact trajectory, handling all three decisions in one mapping can make alignment and fidelity compete with each other \cite{tsgbench,verbalts}.

Our key observation is that paired training examples provide a reusable structural prior. Textual descriptions usually identify a family of similar signals before they determine a unique waveform. If a query is first localized to a semantically coherent family and then grounded to a nearby latent prototype, the generator no longer needs to synthesize the entire signal from an unstructured prior. It models the residual displacement between a plausible prototype and the desired output. This observation is consistent with retrieval-augmented modeling \cite{knnlm,retrievaltsf}, but it requires an architecture that separates where to search from how to refine the retrieved state.

Motivated by this observation, we propose \method, a routing-aware retrieval-residual framework for time series synthesis from textual descriptions. The framework is organized into three stages. First, an unconditional temporal tokenizer constructs a latent space with a high-fidelity decoder \cite{vqvae,timevqvae}. Second, a prototype repository built exclusively from training pairs stores text embeddings and time series latents, and a non-parametric prototype router groups the repository into coarse semantic families. Third, the conditional generator routes a query to relevant families, retrieves a family-aware prototype latent as the start state, and refines it with residual latent flow \cite{flowmatching}. The repository therefore acts as a frozen grounding interface rather than a trainable memory, and the flow model is responsible for generating the query-specific deviation from the retrieved start state. For applications that require multiple candidates, we additionally provide an optional temporal--text pair ranker that scores candidates by query relevance.

Our contributions are as follows:
\begin{itemize}
	\item We formulate text-conditioned time series generation as route--retrieve--refine, separating semantic localization, latent initialization, and waveform synthesis.
	\item We develop a routed prototype construction mechanism that combines semantic family routing with local retrieval to produce a grounded latent starting point for each query.
	\item We design a residual latent flow that refines the retrieved prototype by learning the correction required by the text instead of generating the full latent from a generic prior.
	\item Across six benchmarks, \method\ improves the alignment--fidelity trade-off, supported by component, embedding, transfer, and nearest-neighbor analyses.
\end{itemize}

{\bf Roadmap.} Section~\ref{sec:preliminaries} formalizes the problem setting, Section~\ref{sec:framework} presents the \method\ framework, Section~\ref{sec:experiments} reports empirical results and analysis, and Section~\ref{sec:conclusion} concludes.

\section{Related Work}

\textbf{Text/Attribute-Conditioned Time Series Generation.}
Recent work injects side information into time series synthesis, including clinical reports in Text-to-ECG \cite{texttoecg}, heterogeneous metadata in TimeWeaver \cite{timeweaver}, text-conditioned generation in VerbalTS \cite{verbalts}, and text-controlled generation in BRIDGE \cite{bridge}. These methods demonstrate the usefulness of language conditioning, but they mainly rely on direct conditional generation or diffusion-style guidance. As a result, the model must implicitly decide both the semantic support and the waveform realization. TEdit studies attribute-based editing of an existing series rather than generation from a textual query \cite{tedit}. This setting assumes a source trajectory and therefore does not address where generation should begin when only text is given. Our work explicitly separates semantic localization, prototype retrieval, and residual generation. This gives the generator a grounded latent start state and turns text conditioning into a local refinement problem.

\textbf{Time-Series Generative Modeling.}
Time-series generation has been studied with VAEs, GANs, diffusion, and discrete latent models, including TimeVAE \cite{timevae}, TimeGAN \cite{timegan}, TTS-CGAN \cite{ttscgan}, CSDI \cite{csdi}, Diffusion-TS \cite{diffusionts}, MG-TSD \cite{mgtsd}, DiffTime \cite{difftime}, and TimeVQVAE \cite{timevqvae}, while recent flow-matching methods explore similarity-driven transport \cite{li2026sdflow}, multi-scale synthesis \cite{feng2026uniflow}, and structured initialization \cite{gu2026principal}. Prototype-based methods further improve structural fidelity: TimeDP derives domain prompts from target samples for domain-level control \cite{timedp}, whereas K-ProtoDiff preserves salient local structures without semantic text control \cite{kprotodiff}. In contrast, \method\ supports per-query text control without target references via a retrieved latent prior.

\textbf{Multimodal Alignment for Time Series.}
Recent work aligns time series with language through data-to-text generation \cite{repr2seq}, multimodal forecasting \cite{gpt4mts}, and CLIP-style text-series co-embedding in CTTP \cite{verbalts,patchtst,clip}. Alignment models can score semantic consistency, but a scorer alone does not define how to generate a realistic trajectory. Our generator is grounded by routing, retrieval, and residual flow.

\textbf{Retrieval-Augmented Time Series Modeling.}
Retrieval has appeared in time series forecasting \cite{retrievaltsf} and retrieval-augmented NLP \cite{realm,knnlm}, while prototypical clustering \cite{li2026adaptive}, causal clustering \cite{li2026clusterpatchtst}, and causal disentanglement \cite{zhou2026feddis} organize heterogeneous temporal patterns. Because pure retrieval only returns existing records rather than a new text-specific trajectory, we route each query into semantic prototype families, retrieve within a shared text/latent bank, and generate the residual correction, using historical examples for controllable initialization rather than copying.

\section{Preliminaries}
\label{sec:preliminaries}
\textbf{Problem Setting.}
Let $\mathcal{D}=\{(x_i,c_i)\}_{i=1}^{N}$ be a dataset of time series and text pairs, where $x_i \in \mathbb{R}^{V \times L}$ denotes a $V$-variate time series of length $L$, and $c_i$ is its associated natural-language description. Given a textual query $c$, the goal is to learn a conditional generative model $p_{\theta}(x \mid c)$ from which a synthetic time series can be generated:
\begin{equation}
    \hat{x} \sim p_{\theta}(x \mid c)
\end{equation}
The generated series should be semantically consistent with the textual condition while preserving the statistical characteristics of real time series. We refer to these objectives as text--series alignment and distributional fidelity.

\begin{figure*}[t]
    \centering
    \includegraphics[width=\textwidth]{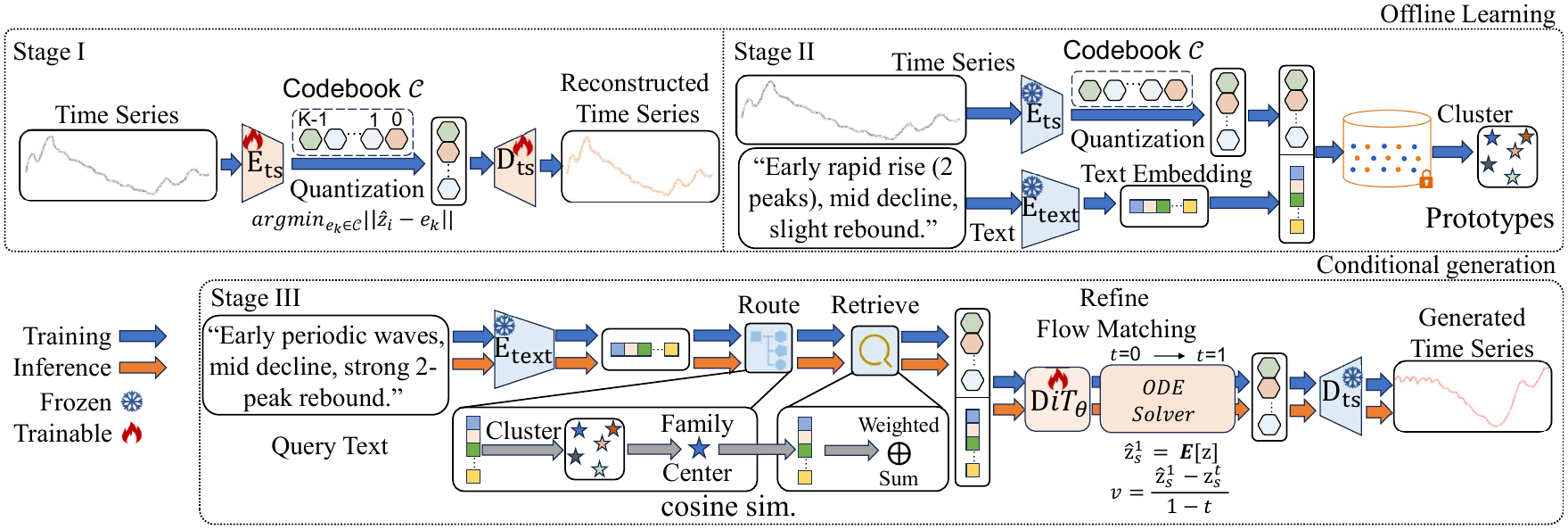}
    \caption{Framework of \method. Stage I learns an unconditional VQ-VAE tokenizer; Stage II builds a frozen prototype bank from training pairs; Stage III routes the query, retrieves a prototype latent, and refines it via residual flow.}
    \label{fig:pipeline}
\end{figure*}

\textbf{Why Explicit Grounding.} 
The central issue lies in how semantic alignment and signal realism interact. A text query does not define a single target trajectory. It narrows the observed distribution to a set of plausible trajectories that share the semantics expressed in the text. For example, the query may specify trend, seasonality, local peaks, or shape motifs, while leaving phase, amplitude, noise, and local variation unresolved. We call this set the \textit{conditional support} of the query. A valid output should be generated from this support, but it need not coincide with any stored training series.
This distinguishes the task from two simpler settings: (1) in \textit{unconditional synthesis}, the model samples from the overall distribution of time series \cite{timevae,timegan,timevqvae,diffusionts,difftime} without selecting patterns according to a text description; (2) in \textit{pure retrieval}, the model selects a grounded historical record, but its answer space is limited to the finite training bank. Generating time series from text requires identifying compatible signal patterns and synthesizing a new trajectory that follows them.

\textbf{Challenge.}
The challenge lies in coupling support selection with waveform synthesis. Nearest-neighbor retrieval identifies support but cannot model variation around retrieved examples.
A direct conditional generator has a continuous output space, but its support selection is implicit: a single mapping must ground the text, resolve the remaining multimodal choices, and synthesize local dynamics at once. Under coarse text, these goals pull apart: prioritizing alignment drifts from the signal distribution, whereas prioritizing realism washes out text-specific detail \cite{promptcast,gpt4mts,timeweaver,verbalts}.

\section{The \method\ Framework}
\label{sec:framework}
The aforementioned observations and challenge  motivate our route--retrieve--refine decomposition, the framework of which is denoted as \method. 
{The philosophy is:  routing identifies a query-relevant semantic neighborhood (\textbf{\emph{where to search}}), retrieval provides a grounded latent start point (\textbf{\emph{where to start}}), and residual flow synthesizes the query-specific correction (\textbf{\emph{how to correct}}).} 
Retrieval is not the final answer, instead, it converts an underdetermined text query into a local generation problem.
\method\ follows the three-stage design, which is  summarized in Figure~\ref{fig:pipeline}. \textbf{Stage I} trains an unconditional temporal VQ-VAE tokenizer, which learns a stable latent space and a decoder that reconstructs realistic time series. \textbf{Stage II} builds a prototype repository exclusively from training pairs by caching each text embedding with the corresponding signal latent. The repository is partitioned into semantic families by non-parametric clustering and then frozen. \textbf{Stage III} performs conditional generation: a query text is routed to relevant prototype families, local retrieval forms a family-aware prototype latent, and residual latent flow refines this prototype into the final 
output.

\subsection{Unconditional Latent Tokenizer}
We adopt a temporal VQ-VAE with encoder $E$ and decoder $D$ \cite{vqvae,timevqvae}. The repository and residual flow use the continuous encoder output $z=E(x)$ before vector quantization. The learned codebook regularizes the latent space and reduces the mismatch between flow-generated latents and the representations used to train the decoder. The tokenizer is trained unconditionally with a reconstruction objective, allowing it to capture the latent structure of the empirical distribution of time series without being affected by textual ambiguity. The decoder then serves as a strong generative backbone: once a plausible latent is found, the decoder can recover a realistic signal.
This stage decouples signal realism from semantic grounding. Rather than generating raw observations from text, the conditional stages operate in a latent space that supports faithful decoding.

\subsection{Routed Prototype Repository}
For each training pair $(x_i,c_i)$, we store $(q_i,z_i)$ in a paired repository. The normalized text embedding $q_i$ serves as the retrieval key, and the corresponding time series latent $z_i$ serves as its value. We cluster the text keys into $G$ prototype families using spherical $k$-means. For family $g$, $\mu_g$ denotes its normalized center in text space, $a_i \in \{1,\dots,G\}$ denotes the assignment of item $i$, and $\bar{z}_g$ denotes the mean of its associated latent values. These quantities are computed once and then frozen. Given query text $c$, we compute its normalized embedding $q$ and route it to the top-$R$ families:
\begin{equation}
	s_g = {q^{\top}\mu_g}/{\tau_r}, \qquad \mathcal{G}(q)=\operatorname{TopR}\left(\{s_g\}_{g=1}^{G}\right)
\end{equation}
We restrict the subsequent search over text keys to the selected families by defining
\begin{equation}
	\mathcal{B}(q)=\{i \mid a_i \in \mathcal{G}(q)\}
\end{equation}
The same routing scores also produce a coarse latent seed:
\begin{equation}
	z_{\text{seed}}={\textstyle\sum_{g \in \mathcal{G}(q)}} \beta_g \bar{z}_g,
	\quad
	\beta_g = \operatorname{softmax}\left(\{s_g\}_{g \in \mathcal{G}(q)}\right)
	\label{eq:seed}
\end{equation}
where more similar families receive greater weight.

\paragraph{Family-Aware Local Retrieval.}
Within $\mathcal{B}(q)$, we select the top-$K$ text keys according to their similarity to $q$ and aggregate their time series latents into a local prototype:
\begin{equation}
	z_{\text{local}} = {\textstyle\sum_{i \in \operatorname{TopK}(\mathcal{B}(q))}} \alpha_i z_i,
	\label{eq:local}
\end{equation}
where
\begin{equation}
	\alpha_i = \frac{\exp(\mathrm{sim}(q,q_i)/\tau)}{\sum_{j \in \operatorname{TopK}(\mathcal{B}(q))} \exp(\mathrm{sim}(q,q_j)/\tau)}
\end{equation}
For normalized $q$ and $q_i$, $\mathrm{sim}(q,q_i)=q^\top q_i$ is cosine similarity.
We then blend it with the family seed:
\begin{equation}
	z_{\text{proto}} = (1-\gamma) z_{\text{local}} + \gamma z_{\text{seed}},
	\label{eq:proto}
\end{equation}
where $\gamma \in [0,1]$ balances local specificity and family stability. The resulting $z_{\text{proto}}$ initializes the residual flow rather than serving as the final output.

\subsection{Residual Latent Flow and Inference}
The routed prototype provides a grounded initialization for generation. For a training pair $(x,c)$, the target latent is $z_{\text{target}}=E(x)$. We learn a residual latent flow model that transforms $z_{\text{proto}}$ into $z_{\text{target}}$. Intuitively, the model does not need to model the entire conditional distribution from scratch. It only needs to bridge the residual displacement between a routed prototype and the target latent.

Given a random interpolation time $t \in [0,1]$, we define a transport path from the routed prototype to the target latent,
\begin{equation}
	z_t=(1-t)z_{\text{proto}}+t z_{\text{target}}, \qquad
	u=z_{\text{target}}-z_{\text{proto}}
	\label{eq:flow-path}
\end{equation}
A velocity network $v_{\theta}$ is trained to predict the target transport direction via flow matching \cite{flowmatching}:
\begin{equation}
	\mathcal{L}_{\text{flow}}=
	\mathbb{E}\left\|v_{\theta}(z_t,t,c)-u\right\|_2^2
	\label{eq:flow-main}
\end{equation}
In addition to the flow objective, the training loss includes auxiliary terms: $\mathcal{L}_{\text{end}}$ encourages the predicted endpoint to approach $z_{\text{target}}$, $\mathcal{L}_{\text{ts}}$ penalizes reconstruction error after decoding, $\mathcal{L}_{\text{ret}}$ regularizes the relation between prototype and target, and $\mathcal{L}_{\text{align}}$ uses a frozen teacher model to promote alignment between text and time series. The objective is
	\begin{equation}
		\mathcal{L}=\mathcal{L}_{\text{flow}}+\lambda_1 \mathcal{L}_{\text{end}}+\lambda_2 \mathcal{L}_{\text{ts}}+\lambda_3 \mathcal{L}_{\text{ret}}+\lambda_4 \mathcal{L}_{\text{align}}
		\label{eq:flow-total}
	\end{equation}
	The auxiliary objectives are detailed in Appendix~\ref{app:implementation}.
	This formulation preserves the tokenizer's benefit: realism comes from the latent space and decoder, while text conditioning enters as structured residual refinement.

At inference, we evolve the retrieved prototype over $t\in[0,1]$ and decode the endpoint:
\begin{equation}
	\begin{aligned}
		&z(0)=z_{\text{proto}}, \qquad \frac{d z(t)}{dt}=v_{\theta}(z(t),t,c)\\
		&\hat{x}=D(Q(z(1)))
	\end{aligned}
	\label{eq:flow-inference}
\end{equation}
Here $Q$ maps each continuous latent to its nearest VQ codebook entry. Appendix~\ref{app:implementation} gives numerical settings.

The burden on the residual flow is captured by the \emph{residual energy} $\mathbb{E}\|z_{\text{target}}-z_{\text{proto}}\|_2^2$, the squared norm of the flow-matching target $u$ in Eq.~\ref{eq:flow-main}. This quantity measures how far the routed prototype lies from the target. A smaller value indicates that the velocity network need only represent a local correction rather than a full text-to-latent mapping. Let $\mathcal{R}_q$ denote the retrieval evidence for a query, including the routed families $\mathcal{G}(q)$, the routed bank $\mathcal{B}(q)$, and the retrieved neighbors, so every prototype \method\ forms, including $z_{\text{proto}}$ (Eq.~\ref{eq:proto}), estimates the target from $\mathcal{R}_q$.

Writing $m=\mathbb{E}[z_{\text{target}}\mid\mathcal{R}_q]$ for the evidence-conditioned target mean, the residual energy decomposes as
\begin{equation}
	\begin{aligned}
		\mathbb{E}\,\|z_{\text{target}} & -z_{\text{proto}}\|_2^2=
		{}                                                                                                                                                                       \\
		                                & \underbrace{\mathbb{E}\big[\operatorname{tr}\operatorname{Var}(z_{\text{target}}\mid\mathcal{R}_q)\big]}_{\text{irreducible residual}}
		+ \underbrace{\mathbb{E}\,\big\|\,m-z_{\text{proto}}\big\|_2^2}_{\text{prototype bias}}
	\end{aligned}
	\label{eq:decomp}
\end{equation}
The first term is the irreducible target variability that remains after routing and retrieval. The second is prototype bias. A useful repository lowers the flow burden when routing reduces uncertainty about the target latent more than prototype aggregation adds estimation error. The blend $\gamma$ balances a local anchor against a noise-robust family seed.

\paragraph{Optional Temporal--Text Pair Ranking.}
Plain inference uses one routed prototype and one residual-flow trajectory. When multiple outputs are desired, the same frozen repository and generator can decode candidates from retrieved instance prototypes, their weighted aggregate, and the family seed. We rank them with a Temporal--Text Pair Ranker (TTPR). Let $e_x$ and $e_c$ be normalized embeddings of the time series and text, respectively, from the frozen multimodal encoders, and let $w_d=\operatorname{softplus}(\omega_d)$ be nonnegative weights learned from training pairs. TTPR uses the weighted cosine
\begin{equation}
	S_{\mathrm{TTPR}}(e_x,e_c)=
	\frac{\sum_d w_d e_{x,d}e_{c,d}}
	{\sqrt{\sum_d w_de_{x,d}^2}\sqrt{\sum_d w_de_{c,d}^2}}
	\label{eq:ttpr-selection}
\end{equation}
The head is trained with symmetric in-batch contrastive loss and a hardest-negative margin while the multimodal encoders remain frozen. Checkpoint selection uses only validation data. TTPR does not update the generator and never uses ground-truth test series. At inference, $\hat{x}^{*}=\arg\max_m S_{\mathrm{TTPR}}(e_{\hat{x}^{(m)}},e_c)$.
Candidate construction and ranking are deliberately separated. Diversity comes from alternative routed start states, whereas TTPR only compares completed candidates with the query and does not alter the residual-flow trajectory. The same generator checkpoint therefore supports plain and optional modes, making metric changes attributable to selection rather than retraining. Learned dimension weights calibrate pair compatibility, while cosine normalization limits norm effects.

\paragraph{Training Protocol and Conditioning Design.}
Training proceeds in the same three stages as Figure~\ref{fig:pipeline}. First, the tokenizer is trained unconditionally for reconstruction, producing a latent space that supports realistic decoding without textual supervision. Second, the retrieval bank $\mathcal{B}=\{(q_i,z_i)\}_{i=1}^{N}$ is built only from the training split by caching a text query embedding and latent code for each training pair, then applying spherical $k$-means to form frozen prototype families. Third, the conditional route-retrieve-refine generator is trained to map routed prototypes to target latents under Eq.~\ref{eq:flow-total}. The repository stays a non-parametric cache.

Two implementation details are important. First, flow training excludes trivial self-retrieval whenever the paired item can be identified in the bank. This prevents the model from collapsing to identity lookup and forces it to learn residual transport from neighboring prototypes. Second, the retrieval space and flow-conditioning space are decoupled. Retrieval can be carried out in the shared embedding space for text and time series, while the velocity field can be conditioned on backbone text features, projected embeddings from the alignment model, or a hybrid of the two. The hybrid setting is useful because aligned multimodal features supply a global prior, whereas token-level text features preserve lexical detail for cross-attention inside the flow network.

\section{Experimental Evaluation}
\label{sec:experiments}
\textbf{Research Questions.}
Our experiments study six research questions: \textbf{RQ1:} How does \method\ compare with the reported baselines in alignment and fidelity? \textbf{RQ2:} How does it behave under strict zero-shot and few-shot transfer between Synth-M and Synth-U? \textbf{RQ3:} How do its components and optional selection affect performance on Synth-M? \textbf{RQ4:} How closely do generated samples align with held-out real data? \textbf{RQ5:} Do routing and retrieval provide semantically relevant local anchors? \textbf{RQ6:} Do refined outputs differ from their retrieved training examples on Synth-M?

\textbf{Datasets, Metrics, and Baseline.} Our evaluation covers six benchmarks: Synth-M, BlindWays, Weather, Synth-U, ETTm1, and Traffic. They span both multivariate and univariate settings, with sequence lengths from 36 to 600 and variable counts from 1 to 72. We report CTTP for text-series alignment, FID for series-level distributional fidelity, and JFTSD for joint text-series distributional discrepancy, following the VerbalTS evaluation protocol \cite{verbalts}. We compare against VerbalTS, TimeVQVAE \cite{timevqvae}, DiffTime \cite{difftime}, TimeWeaver \cite{timeweaver}, and TEdit \cite{tedit}. We further include cross-dataset transfer tests to separate strict zero-shot transfer from few-shot target-domain adaptation and to examine how the learned temporal prior behaves when the retrieval bank is rebuilt on a new target domain.
We use plain inference for every main benchmark result: one routed prototype is followed by one residual-flow trajectory.

\textbf{Implementation Details.} All experiments follow the same stage-wise training logic: an unconditional tokenizer is trained first, the repository bank is built from the training split, and the residual flow model is trained on top of the latent backbone. The retrieval text encoder is a Long-CLIP model trained to align text with time series and remains frozen during repository construction and generator training. During training, the retrieval module excludes exact self-matches whenever possible so that the flow model must learn to refine nearby prototypes.
Compared with direct conditional generation, this design changes both the start state and the source of controllability. Instead of sampling from a generic prior and asking one generator to resolve all uncertainty, \method\ starts from an explicit routed prototype latent and exposes query-time control through routing width, retrieval width, and flow depth. Optional selection affects only which sample is returned and never changes how the backbone is trained.

\textbf{Evaluation Protocol.} For each held-out description, the evaluation returns one generated time series. The main benchmark tables use plain inference for all datasets, so the reported numbers share the same route--retrieve--refine protocol without post-hoc metric optimization. To keep alignment and fidelity comparable, we always report CTTP, FID, and JFTSD together.
The comparison follows the VerbalTS protocol: baseline rows are taken from the reported VerbalTS table, while our rows use the same metric definitions and official train/validation/test partitions. Following VerbalTS, we report the mean and standard deviation over three random runs. The bank uses only the training split (no test queries), and the tokenizer is trained without text.

\subsection{Overall Comparison (RQ1)}
Tables~\ref{tab:multi-results} and~\ref{tab:uni-results} summarize the main comparison. We keep the metric order consistent with the VerbalTS main table, namely FID / JFTSD / CTTP. For our method, each row uses the same route--retrieve--refine backbone under plain inference.
Three patterns emerge. First, under plain inference, the framework improves FID/JFTSD on all datasets and improves CTTP on BlindWays, Weather, Synth-U, ETTm1, and Traffic over VerbalTS. Second, the clearest advantage appears on fidelity-oriented metrics, suggesting that semantically localized prototypes reduce distributional drift during generation. This effect is especially strong on Synth-U, where FID/JFTSD drop from 28.29/32.26 to 5.38/7.72 while CTTP rises from 37.56 to 41.90. Third, on competitive Weather, the plain backbone improves all three metrics, and beats VerbalTS on Synth-M FID/JFTSD without post-hoc selection.

\begin{table*}[t]
	\centering
	\resizebox{0.92\textwidth}{!}{
		\begin{tabular}{ll|ccc|ccc|ccc}
				\toprule
				\multirow{2}{*}{Condition} & \multirow{2}{*}{Method} & \multicolumn{3}{c|}{Synth-M} & \multicolumn{3}{c|}{BlindWays} & \multicolumn{3}{c}{Weather}                                                                                                                                                         \\
			                           &                         & FID $\downarrow$             & JFTSD $\downarrow$             & CTTP $\uparrow$             & FID $\downarrow$       & JFTSD $\downarrow$     & CTTP $\uparrow$         & FID $\downarrow$       & JFTSD $\downarrow$     & CTTP $\uparrow$         \\
			\midrule
			Class                      & TimeVQVAE               & 83.17$\pm$0.13               & 94.16$\pm$0.10                 & 51.23$\pm$0.22              & 29.48$\pm$3.30         & 36.87$\pm$3.20         & 8.63$\pm$0.09           & 54.26$\pm$0.30         & 59.46$\pm$0.25         & 22.19$\pm$0.10          \\
			\midrule
			Constraint                 & DiffTime                & 49.87$\pm$1.12               & 96.86$\pm$1.40                 & 21.60$\pm$0.40              & 58.32$\pm$29.41        & 66.21$\pm$29.37        & 7.14$\pm$0.73           & 50.90$\pm$0.97         & 68.88$\pm$0.51         & 14.48$\pm$0.17          \\
			\midrule
			\multirow{2}{*}{Attribute} & TimeWeaver              & 43.38$\pm$0.00               & 59.59$\pm$0.00                 & 52.15$\pm$0.00              & 51.31$\pm$26.27        & 59.22$\pm$26.29        & 7.50$\pm$0.48           & 16.07$\pm$0.11         & 19.79$\pm$0.20         & 27.27$\pm$0.13          \\
			                           & TEdit                   & 41.94$\pm$1.92               & 58.08$\pm$1.59                 & 52.55$\pm$0.20              & 28.96$\pm$2.96         & 36.73$\pm$2.91         & 7.96$\pm$0.41           & 14.86$\pm$0.31         & 18.33$\pm$0.30         & 27.56$\pm$0.07          \\
			\midrule
			\multirow{2}{*}{Text}      & VerbalTS                & 29.05$\pm$0.62               & 32.91$\pm$0.62                 & \textbf{64.13$\pm$0.06}     & 27.63$\pm$1.49         & 34.40$\pm$1.55         & 9.18$\pm$0.26           & 6.13$\pm$0.21          & 8.56$\pm$0.21          & 30.62$\pm$0.03          \\
			                           & \method                 & \textbf{4.91$\pm$0.48}       & \textbf{15.22$\pm$0.37}        & 61.13$\pm$0.03              & \textbf{7.12$\pm$0.96} & \textbf{8.35$\pm$1.12} & \textbf{10.07$\pm$0.34} & \textbf{6.06$\pm$0.19} & \textbf{8.03$\pm$0.16} & \textbf{30.78$\pm$0.05} \\
				\bottomrule
		\end{tabular}
	}
	\caption{Multivariate benchmark results. Lower is better for FID/JFTSD; higher is better for CTTP.}
	\label{tab:multi-results}
\end{table*}

\begin{table*}[t]
	\centering
	\resizebox{0.92\textwidth}{!}{
		\begin{tabular}{ll|ccc|ccc|ccc}
				\toprule
			\multirow{2}{*}{Condition} & \multirow{2}{*}{Method} & \multicolumn{3}{c|}{Synth-U} & \multicolumn{3}{c|}{ETTm1} & \multicolumn{3}{c}{Traffic}                                                                                                                                                          \\
			                           &                         & FID $\downarrow$             & JFTSD $\downarrow$         & CTTP $\uparrow$             & FID $\downarrow$       & JFTSD $\downarrow$     & CTTP $\uparrow$         & FID $\downarrow$        & JFTSD $\downarrow$      & CTTP $\uparrow$        \\
			\midrule
			Class                      & TimeVQVAE               & 41.29$\pm$1.23               & 54.47$\pm$1.01             & 26.94$\pm$0.07              & 26.84$\pm$0.91         & 30.19$\pm$0.94         & 10.56$\pm$0.16          & 40.47$\pm$0.57          & 42.68$\pm$0.52          & 8.52$\pm$0.08          \\
			\midrule
			Constraint                 & DiffTime                & 45.42$\pm$1.72               & 72.94$\pm$1.53             & 12.79$\pm$0.12              & 59.14$\pm$1.75         & 66.37$\pm$1.66         & 2.33$\pm$0.10           & 100.60$\pm$3.76         & 104.27$\pm$3.75         & 3.89$\pm$0.07          \\
			\midrule
			\multirow{2}{*}{Attribute} & TimeWeaver              & 36.38$\pm$1.26               & 49.96$\pm$1.07             & 27.95$\pm$0.08              & 32.90$\pm$0.55         & 36.26$\pm$0.51         & 10.34$\pm$0.05          & 44.34$\pm$1.69          & 46.66$\pm$1.67          & 8.31$\pm$0.05          \\
			                           & TEdit                   & 36.52$\pm$0.57               & 49.92$\pm$0.48             & 28.09$\pm$0.06              & 33.04$\pm$0.45         & 36.38$\pm$0.46         & 10.34$\pm$0.05          & 45.82$\pm$1.83          & 48.19$\pm$1.82          & 8.20$\pm$0.03          \\
			\midrule
			\multirow{2}{*}{Text}      & VerbalTS                & 28.29$\pm$0.29               & 32.26$\pm$0.23             & 37.56$\pm$0.07              & 24.19$\pm$0.53         & 27.10$\pm$0.58         & 11.10$\pm$0.10          & 37.03$\pm$1.53          & 39.03$\pm$1.54          & 8.43$\pm$0.03          \\
			                           & \method                 & \textbf{5.38$\pm$0.13}       & \textbf{7.72$\pm$0.26}     & \textbf{41.90$\pm$0.09}     & \textbf{8.09$\pm$0.42} & \textbf{9.03$\pm$0.44} & \textbf{14.22$\pm$0.02} & \textbf{11.29$\pm$0.69} & \textbf{17.98$\pm$1.17} & \textbf{8.96$\pm$0.03} \\
				\bottomrule
		\end{tabular}
	}
	\caption{Univariate benchmark results. Lower is better for FID/JFTSD; higher is better for CTTP.}
	\label{tab:uni-results}
\end{table*}


\begin{figure*}[t]
	\centering
	\begin{minipage}[t]{0.49\textwidth}
		\centering
		\includegraphics[width=\linewidth]{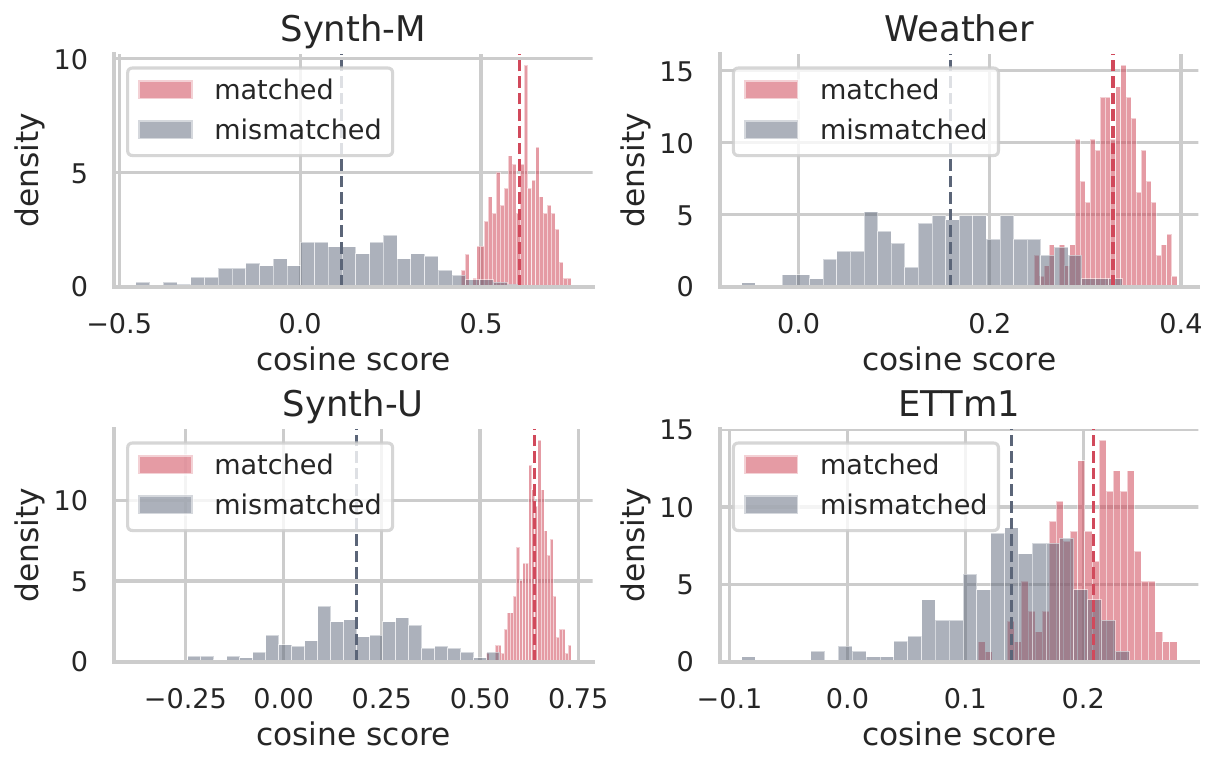}
		\par{\small (a) CTTP score separation on test samples}
	\end{minipage}
	\hfill
	\begin{minipage}[t]{0.49\textwidth}
		\centering
		\includegraphics[height=0.63\linewidth]{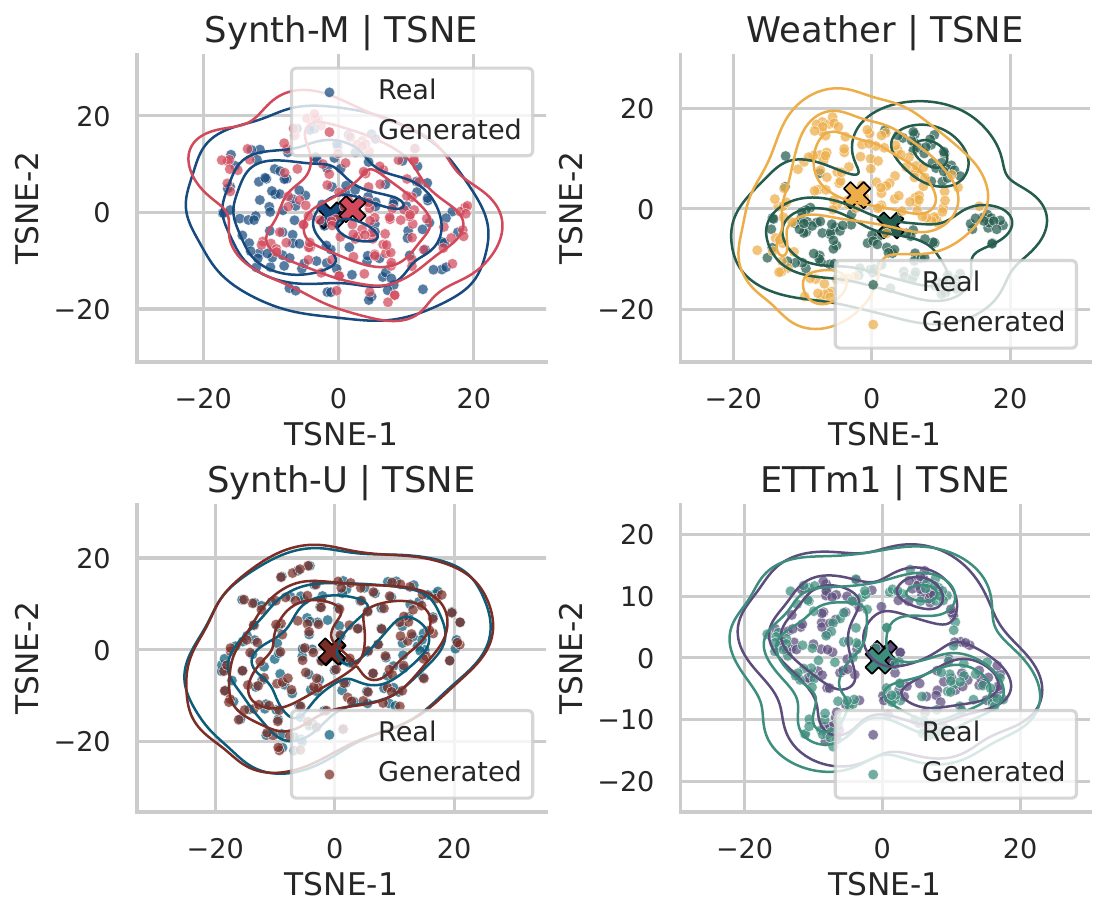}
		\par{\small (b) Real vs. generated t-SNE in CTTP embedding space}
	\end{minipage}
	\par\medskip
	\begin{minipage}[t]{0.49\textwidth}
		\centering
		\includegraphics[width=\linewidth]{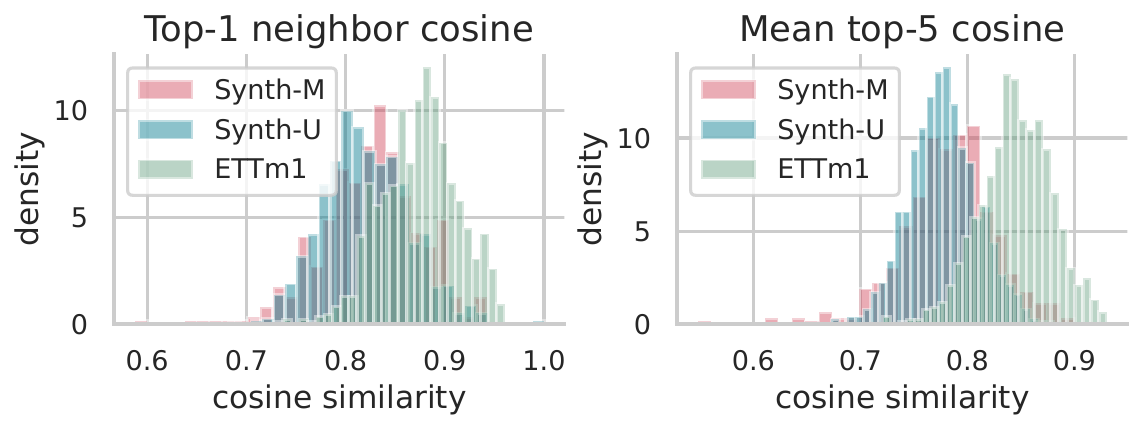}
		\par{\small (c) Retrieval similarity distributions}
	\end{minipage}
	\hfill
	\begin{minipage}[t]{0.49\textwidth}
		\centering
		\includegraphics[width=\linewidth]{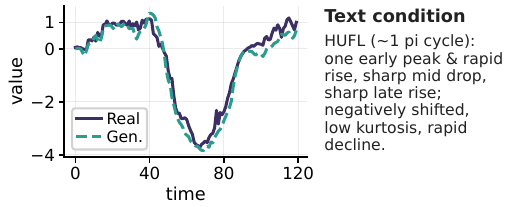}
		\par{\small (d) ETTm1 real/generated example (cosine 0.9773; MSE 0.1131)}
	\end{minipage}
	\caption{Alignment, distribution, retrieval, and qualitative diagnostics.}
	\label{fig:diagnostic-analysis}
\end{figure*}

\subsection{Cross-Dataset Transfer (RQ2)}
We further evaluate the cross-dataset behavior of the route--retrieve--refine decomposition. \emph{Strict zero-shot} applies a source-domain generator to target-domain text queries without updating the tokenizer, retrieval bank, or flow model. When source and target shapes differ, a deterministic length/channel adapter is used for metric compatibility. \emph{Few-shot adaptation} initializes from compatible source weights, builds a compact target bank, and updates the model on a small target subset.

\begin{table}[t]
	\centering
	\small
	\resizebox{\columnwidth}{!}{
		\begin{tabular}{lllccc}
				\toprule
			Source                   & Target                   & Protocol & FID $\downarrow$ & JFTSD $\downarrow$ & CTTP $\uparrow$ \\
			\midrule
			\multirow{3}{*}{Synth-M} & \multirow{3}{*}{Synth-U} & Zero     & 159.41$\pm$1.88  & 167.52$\pm$1.71    & 13.31$\pm$0.09  \\
			                         &                          & Few-256  & 20.39$\pm$0.15   & 29.35$\pm$0.17     & 28.05$\pm$0.09  \\
			                         &                          & Few-512  & 16.95$\pm$0.34   & 25.42$\pm$0.37     & 37.73$\pm$0.07  \\
			\midrule
			\multirow{3}{*}{Synth-U} & \multirow{3}{*}{Synth-M} & Zero     & 151.11$\pm$0.75  & 168.70$\pm$0.39    & 35.37$\pm$0.14  \\
			                         &                          & Few-256  & 6.28$\pm$0.26    & 19.82$\pm$0.33     & 51.18$\pm$0.05  \\
			                         &                          & Few-512  & 5.61$\pm$0.19    & 17.48$\pm$0.17     & 58.94$\pm$0.04  \\
				\bottomrule
		\end{tabular}
	}
	\caption{Cross-dataset transfer. ``Zero'' uses no target training pairs, while ``few'' uses a compact target subset for adaptation.}
	\label{tab:transfer}
	\label{tab:zero-shot}
\end{table}

Table~\ref{tab:transfer} shows that target-domain evidence quickly improves transfer behavior. Strict zero-shot provides a source-only reference point, while few-shot adaptation substantially improves the metrics and benefits further when the target bank grows from 256 to 512 examples. The asymmetry reflects how well the source temporal prior matches target prototype geometry across the route--retrieve--refine interface.

The transfer results complement the main benchmark. In-domain training gives the strongest fidelity because the tokenizer, prototype bank, and flow share the same target distribution. Few-shot adaptation shows how the same decomposition can be re-anchored with compact target evidence: temporal decoding and residual refinement can be carried over, while routing and retrieval provide the target-domain anchor. This pattern supports the central architectural claim that \method\ is a reusable route--retrieve--refine decomposition rather than a monolithic text-conditioned generator.

\subsection{Component and Selection Effects (RQ3)}
To isolate the role of each stage, Table~\ref{tab:ablation} reports component ablations and optional TTPR selection on Synth-M.
Removing residual flow, prototype retrieval, or routing causes clear degradation, while the smaller effect of removing the family seed shows that it complements rather than replaces local retrieval. Optional TTPR selection raises CTTP from 61.13 to 64.58 with FID/JFTSD of 6.68/15.88.
This comparison exposes a controllable operating point rather than a different backbone. Relative to plain inference, TTPR improves CTTP by 3.45 points while changing FID/JFTSD by 1.77/0.66. Both fidelity metrics remain substantially below the VerbalTS values of 29.05/32.91. Candidate ranking therefore prioritizes semantic agreement among outputs that already inherit strong tokenizer fidelity. Since main comparisons use one trajectory, this remains optional for multi-candidate settings.
Figure~\ref{fig:diagnostic-analysis}(a) supports this interpretation: the matched-minus-mismatched CTTP gap is about 0.49 on Synth-M, 0.17 on Weather, 0.45 on Synth-U, and 0.07 on ETTm1. These profiles characterize evaluator reliability across datasets.

\begin{table}[t]
	\centering
	\small
	\resizebox{\columnwidth}{!}{
		\begin{tabular}{lccc}
				\toprule
			\multicolumn{4}{c}{\textbf{Component and selection variants}}                                            \\
			\midrule
			Variant                   & FID $\downarrow$     & JFTSD $\downarrow$      & CTTP $\uparrow$             \\
			\midrule
			\method\ (plain, main)    & \textbf{4.91}        & \textbf{15.22}          & 61.13                       \\
			\method\ + TTPR selection & 6.68                 & 15.88                   & \textbf{64.58}              \\
			Prototype only (w/o flow) & 39.67                & 41.90                   & 43.27                       \\
			w/o prototype retrieval   & 30.75                & 37.96                   & 53.51                       \\
			w/o route                 & 17.39                & 19.96                   & 52.17                       \\
			w/o family seed blend     & 5.22                 & 15.69                   & 60.84                       \\
			\midrule
			\multicolumn{4}{c}{\textbf{Nearest-neighbor anti-copy analysis}}                                         \\
			\midrule
			Variant                   & CTTP cos. $\uparrow$ & NN-train MSE $\uparrow$ & Proto-output MSE $\uparrow$ \\
			\midrule
			Nearest retrieved series  & 0.509                & 0.000                   & --                          \\
			Decoded prototype         & 0.510                & 0.489                   & 1.151                       \\
			\method\ output           & \textbf{0.568}       & \textbf{0.544}          & 1.151                       \\
				\bottomrule
		\end{tabular}
	}
	\caption{Component, optional TTPR selection, and anti-copy analysis on Synth-M. CTTP cos. is cosine similarity in the CTTP co-embedding space. Distances are raw-space MSE.}
	\label{tab:ablation}
	\label{tab:anticopy}
\end{table}

\subsection{Real--Generated Alignment (RQ4)}
To study whether the generated series remain close to held-out real samples, we compare real and generated test samples in the CTTP embedding space. Figure~\ref{fig:diagnostic-analysis}(b) places both sets in the same projection for each dataset, allowing a direct assessment of their distributional overlap.
The projection matches the metrics: real/generated overlap is strong on Synth-U but broader on Weather. Centroid distances are 0.98 on Synth-U and 5.73 on Weather. A Synth-M VQ-VAE latent check gives the same result: retrieved prototypes are closer to held-out targets than random starts (24.89 vs.\ 37.03), as are final outputs (34.56 vs.\ 39.51). Figure~\ref{fig:diagnostic-analysis}(d) provides an instance-level complement: the ETTm1 output follows the long rise, sharp decline, and recovery of the real trajectory while retaining local variation.
The latent diagnostic is a support-localization test rather than a paired reconstruction score. Repository prototypes lie directly on empirical training support, so their nearest distance to held-out latents can be lower than that of query-refined outputs. Residual flow intentionally moves the prototype toward the specific textual condition. The relevant comparison is therefore the final output against random-start generation. Its lower distance, together with improved CTTP, indicates that refinement gains semantic specificity without leaving the learned latent neighborhood.

\subsection{Why Routing and Retrieval Help (RQ5)}
The proposed framework benefits from two desired repository properties: the retrieval bank should provide meaningful starting points, and the bank should exhibit enough semantic structure to support coarse routing. Figure~\ref{fig:diagnostic-analysis}(c) is consistent with both properties: nearest-neighbor and top-$K$ similarities concentrate at high cosine values across datasets, indicating that routed retrieval supplies semantically close anchors rather than arbitrary bank entries.
This supports the role of routing and retrieval: routing removes coarse semantic ambiguity, local retrieval supplies a start point, and residual flow operates in a local regime where preserving fidelity is easier.
The two stages are therefore complementary rather than interchangeable. Retrieval over the full bank must compare a query against unrelated signal families, whereas routing alone reduces the repository to a coarse family mean and cannot preserve instance-level temporal detail. Their composition first narrows the semantic support and then selects local evidence within that support, allowing the residual flow to model local variation, not cross-family transport.

\subsection{Nearest-Neighbor Anti-Copy Analysis (RQ6)}
\label{sec:anticopy}
Table~\ref{tab:anticopy} also reports a nearest-neighbor anti-copy check. The retrieved raw exemplar has zero nearest-neighbor train distance because it is itself a training item. In contrast, the final output attains higher query alignment while remaining farther from the training bank than the decoded prototype, supporting the view that retrieval provides a latent start point rather than a copied answer.
The results support the route--retrieve--refine decomposition rather than a separate post-hoc module. Direct conditional generation solves grounding and waveform realization jointly, whereas \method\ assigns coarse localization to frozen routing, initialization to local retrieval, and query-specific correction to residual flow. The training-split repository is used only as a query-time interface. Held-out series never enter the bank. Retrieval therefore localizes generation near the learned latent support without returning a stored answer. Few-shot transfer reinforces this view: a compact target bank re-anchors the generator while the tokenizer and flow retain reusable temporal operations.

\section{Conclusion and Limitations}
\label{sec:conclusion}
Text-conditioned time series generation requires balancing semantic alignment with fidelity to the signal distribution. We introduced \method, which addresses this challenge through semantic routing, retrieved latent initialization, and residual refinement. Compared with state-of-the-art baselines, \method\ achieves lower FID and JFTSD on all six datasets and higher CTTP on five, demonstrating a strong balance between fidelity and text alignment. Component ablations support the three-stage design, while the anti-copy analysis indicates that generation extends beyond direct reuse of training examples. Overall, these results establish retrieval-grounded generation as an effective alternative to learning a direct text-to-signal mapping. In terms of limitations, our evaluation focuses on standard offline benchmarks with a fixed training repository. Evolving data collections and application-specific constraints remain outside the current scope. Extending the framework through adaptive repository construction, uncertainty-aware routing, and online bank updates to better support sparse, non-stationary, or shifted domains---as well as exploring richer multimodal conditioning and downstream task-driven evaluation---are important directions for future work.

\section*{Acknowledgments}
This work was supported in part by the National Key R\&D Program of China under Grant No. 2023YFB4502400, in part by the Fundamental and Interdisciplinary Disciplines Breakthrough Plan of the Ministry of Education of China under Grant No. JYB2025XDXM901, in part by the National Natural Science Foundation of China under Grant Nos. 62272223, U22A2031, U24B20153, 62402212, 62372296, and 62441236, in part by the New Generation Information Technology Innovation Project 2023 (2023IT196), in part by the Fundamental Research Funds for the Central Universities under Grant Nos. 2024300349 and 2025300309, in part by the Natural Science Foundation for Young Scientists of Jiangsu Province under Grant No. BK20241245, in part by the Collaborative Innovation Center of Novel Software Technology and Industrialization, Nanjing University, and in part by the Overseas Open Project of the State Key Laboratory of Novel Software Technology, Nanjing University, China (Grant No. KFKT2026A02).

\bibliography{references}

\clearpage
\appendix
\section{Appendices}
\label{app:residual-proof}

\subsection{Additional Implementation Details}
\label{app:implementation}

\paragraph{Auxiliary Training Objectives.}
Let
\begin{equation}
	z_{\text{pred}}=z_t+(1-t)v_{\theta}(z_t,t,c),
	\qquad
	\hat{x}=D(Q(z_{\text{pred}})).
\end{equation}
The endpoint, reconstruction, and retrieval losses are
\begin{equation}
	\begin{aligned}
		\mathcal{L}_{\text{end}}
		&=\operatorname{SmoothL1}(z_{\text{pred}},z_{\text{target}}),\\
		\mathcal{L}_{\text{ts}}
		&=\operatorname{MSE}(\hat{x},x),\\
		\mathcal{L}_{\text{ret}}
		&=\operatorname{SmoothL1}(z_{\text{proto}},z_{\text{target}}).
	\end{aligned}
\end{equation}
For a batch, let $U$ and $V$ denote the embeddings of time series and text, respectively, produced by the frozen alignment teacher, and let $A=UV^{\top}$. The alignment loss is
\begin{equation}
	\mathcal{L}_{\text{align}}
	=\frac{1}{2}\left[
	\operatorname{CE}(A,I)+\operatorname{CE}(A^{\top},I)
	\right],
\end{equation}
where $I$ denotes the diagonal matching labels.

\paragraph{Core Settings and Inference.}
We use $(\lambda_1,\lambda_2,\lambda_3,\lambda_4)=(0.5,1.0,0.1,0.1)$, $G=64$ prototype families, and the top $R=2$ families per query. Retrieval uses $K=8$ neighbors during training and $K=1$ during inference, with $\tau_r=\tau=0.15$ and $\gamma=0.25$. At inference, we integrate the residual flow with the Euler solver. We use 25 steps and a classifier-free guidance scale of 2.5 for Synth-M, Synth-U, ETTm1, and Traffic. BlindWays and Weather use 50 steps with guidance scales of 3.0 and 5.0, respectively.

\subsection{Qualitative Examples}
\label{app:qualitative}
\begin{figure*}[!p]
	\centering
	\begingroup
	\setlength{\tabcolsep}{1pt}
	\begin{tabular}{@{}cc@{}}
		\includegraphics[width=0.45\textwidth]{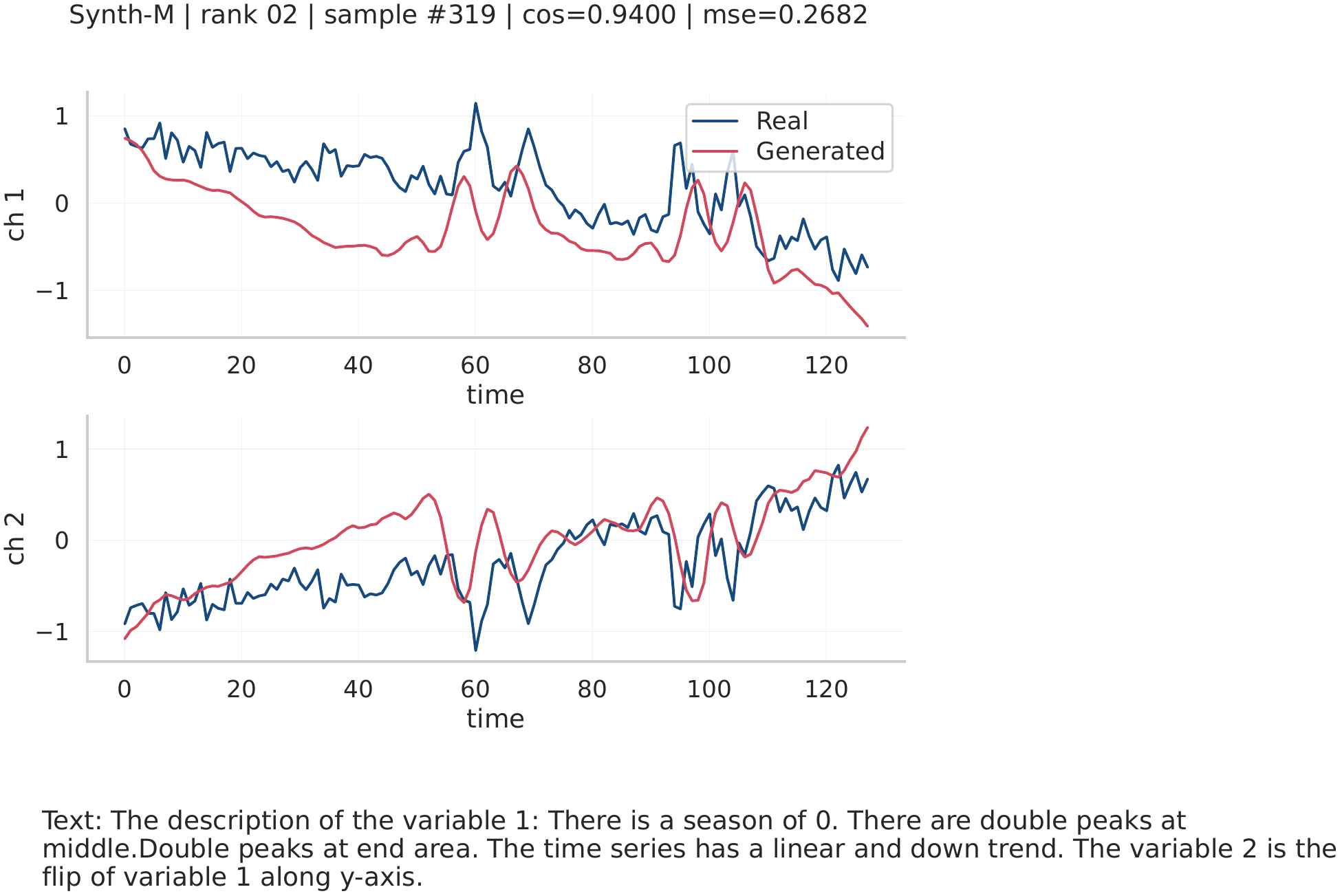}   &
		\includegraphics[width=0.45\textwidth]{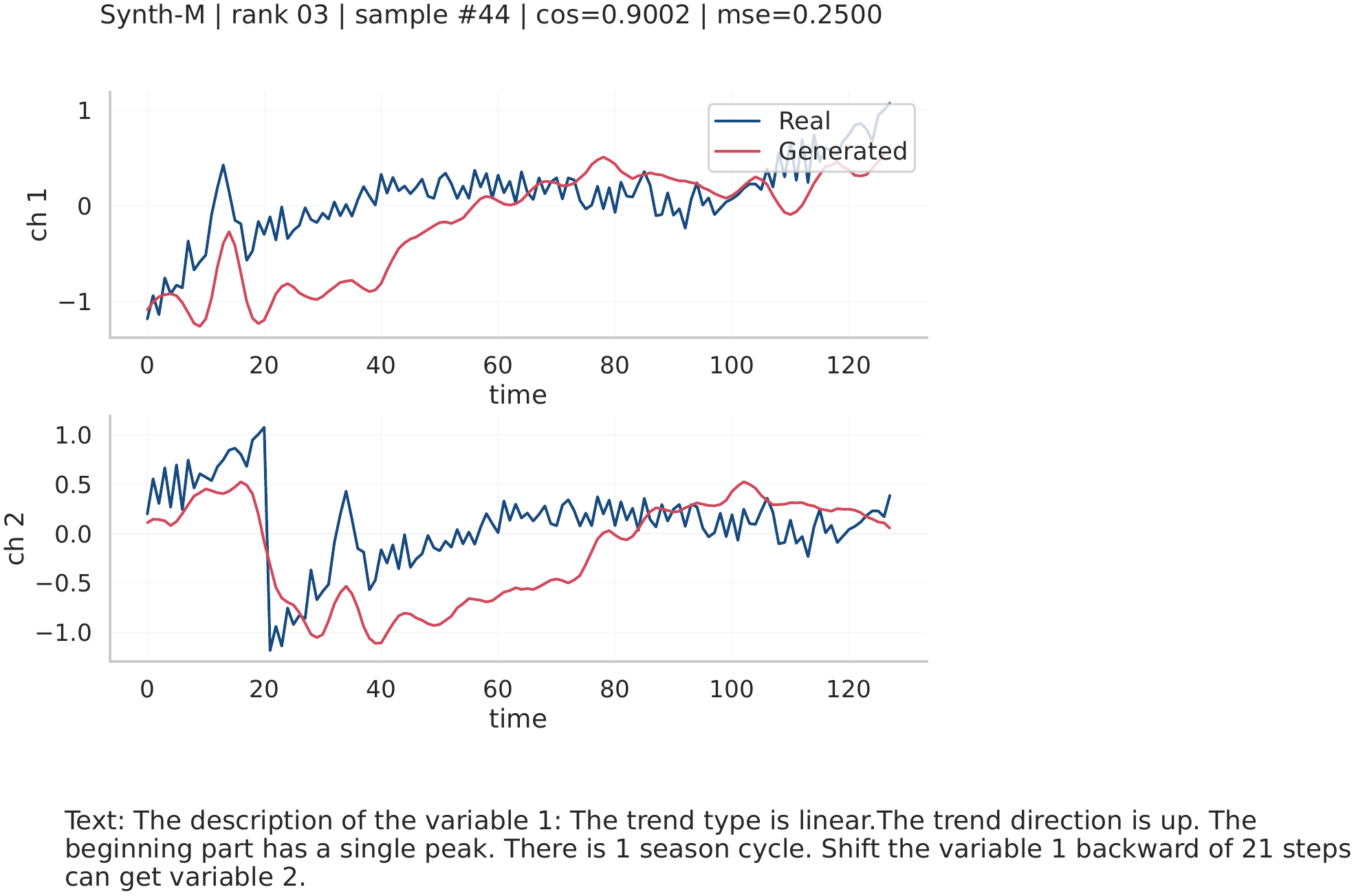}                             \\
		{\small Synth-M Pair 1}                                                                           & {\small Synth-M Pair 2} \\
		\includegraphics[width=0.42\textwidth]{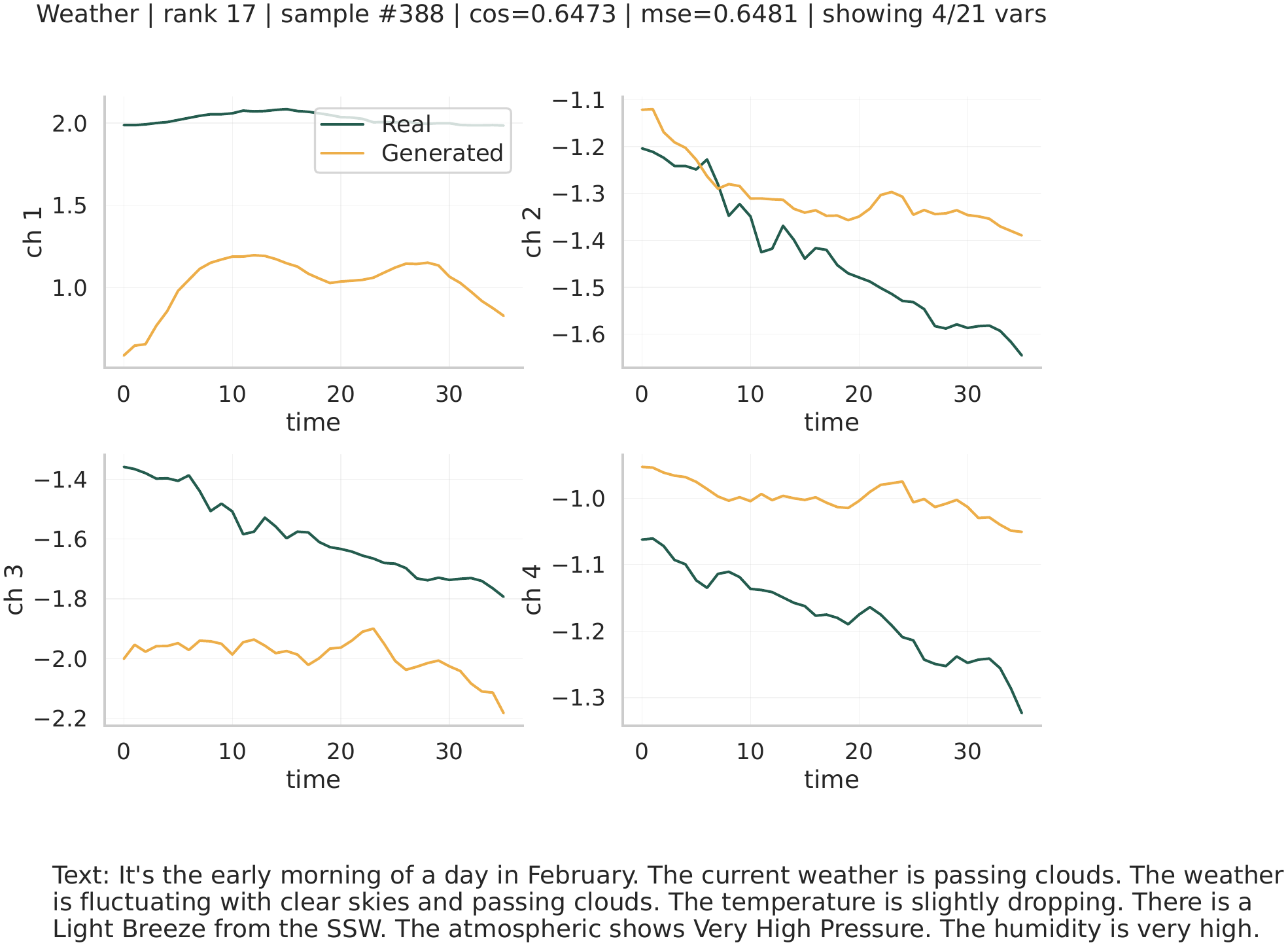} &
		\includegraphics[width=0.42\textwidth]{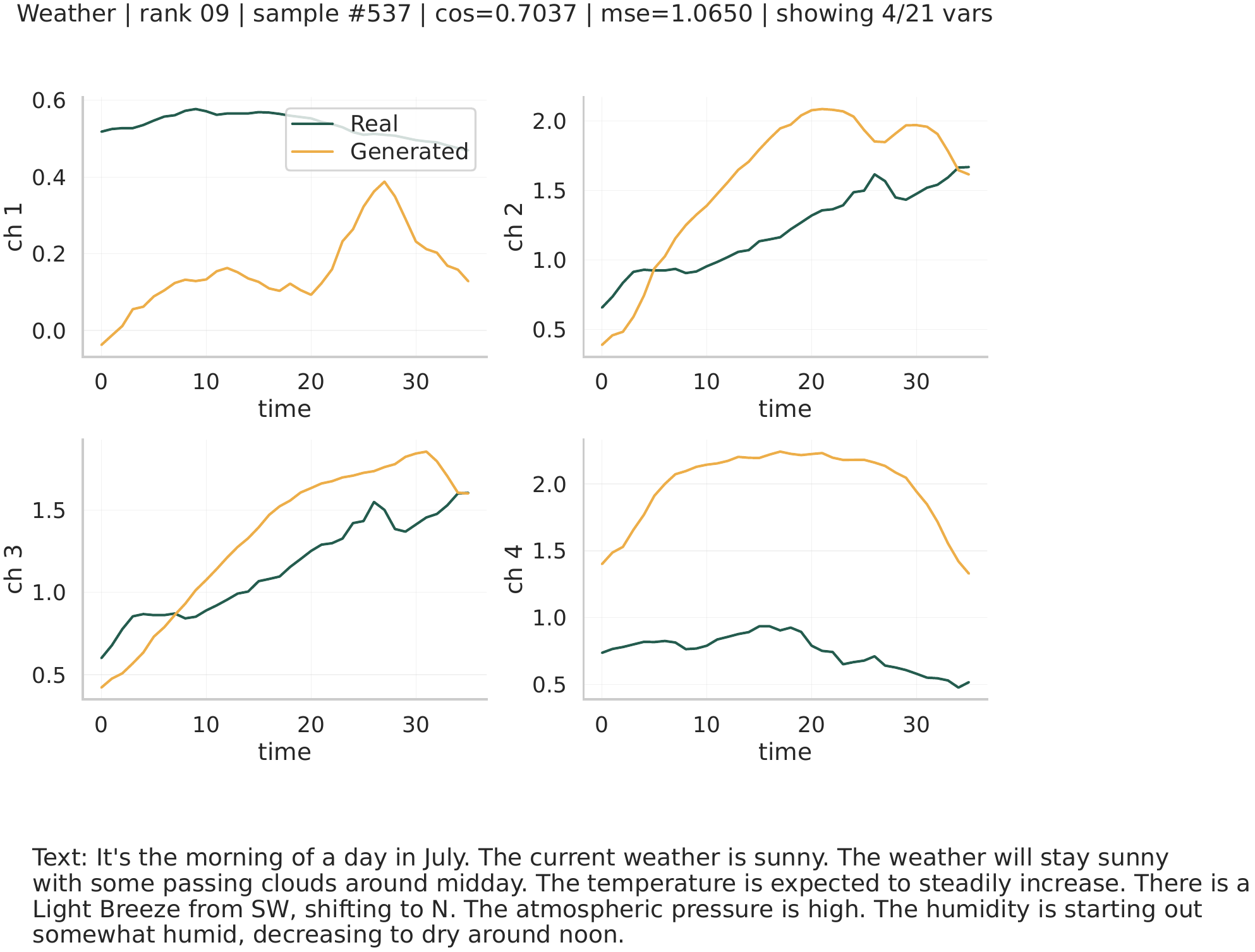}                           \\
		{\small Weather Pair 1}                                                                           & {\small Weather Pair 2} \\
		\includegraphics[width=0.45\textwidth]{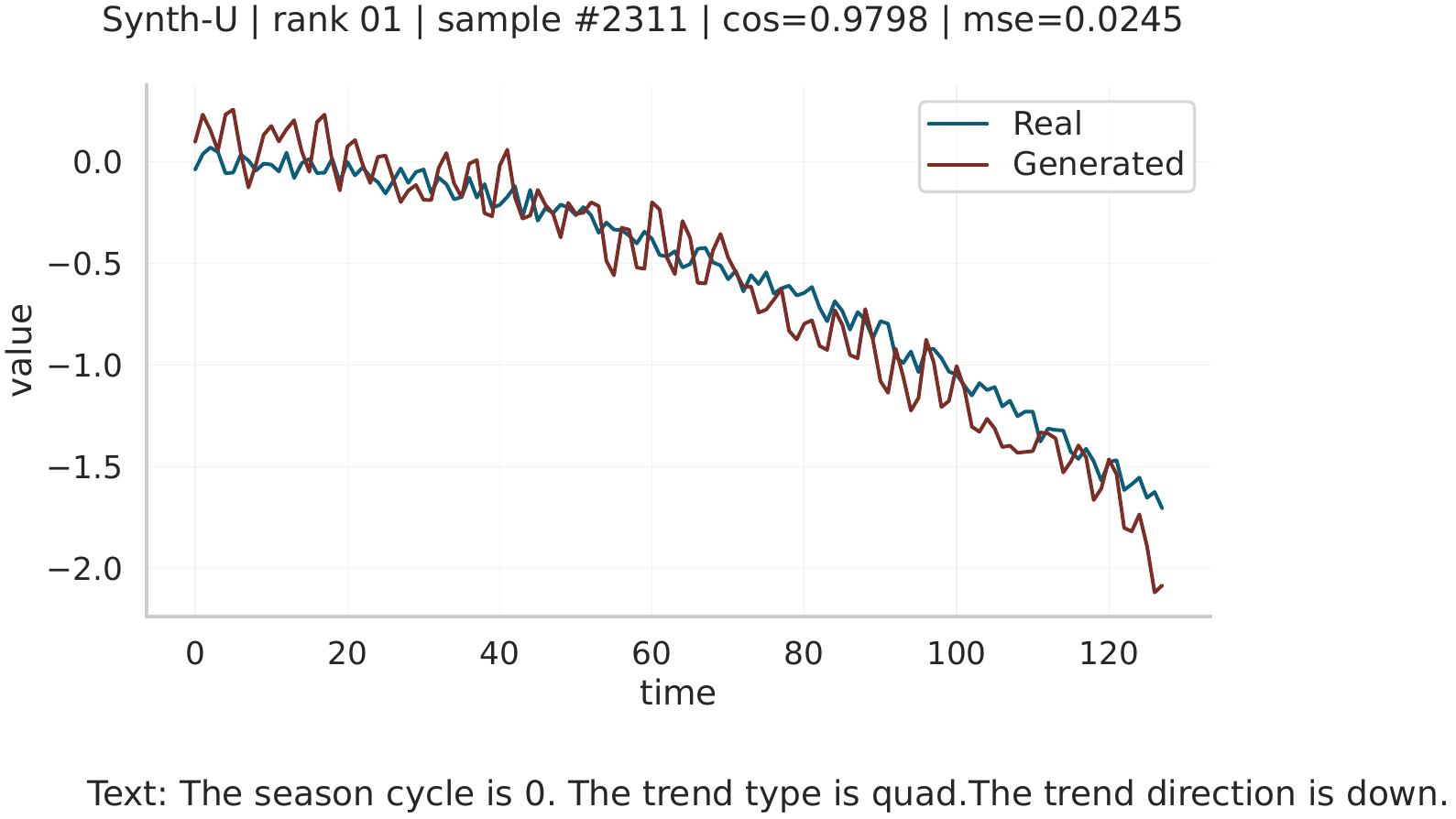}   &
		\includegraphics[width=0.45\textwidth]{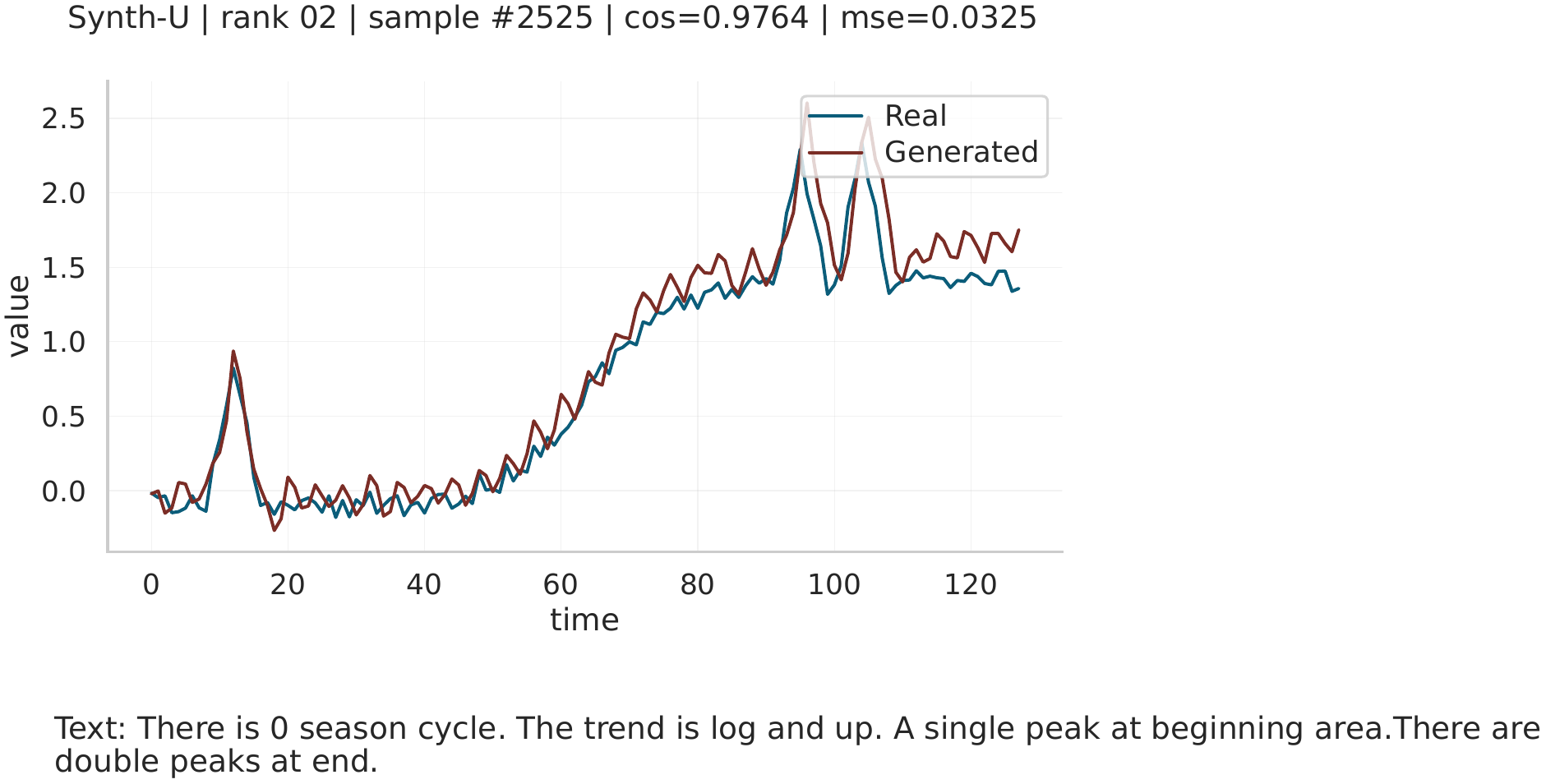}                             \\
		{\small Synth-U Pair 1}                                                                           & {\small Synth-U Pair 2} \\
		\includegraphics[width=0.45\textwidth]{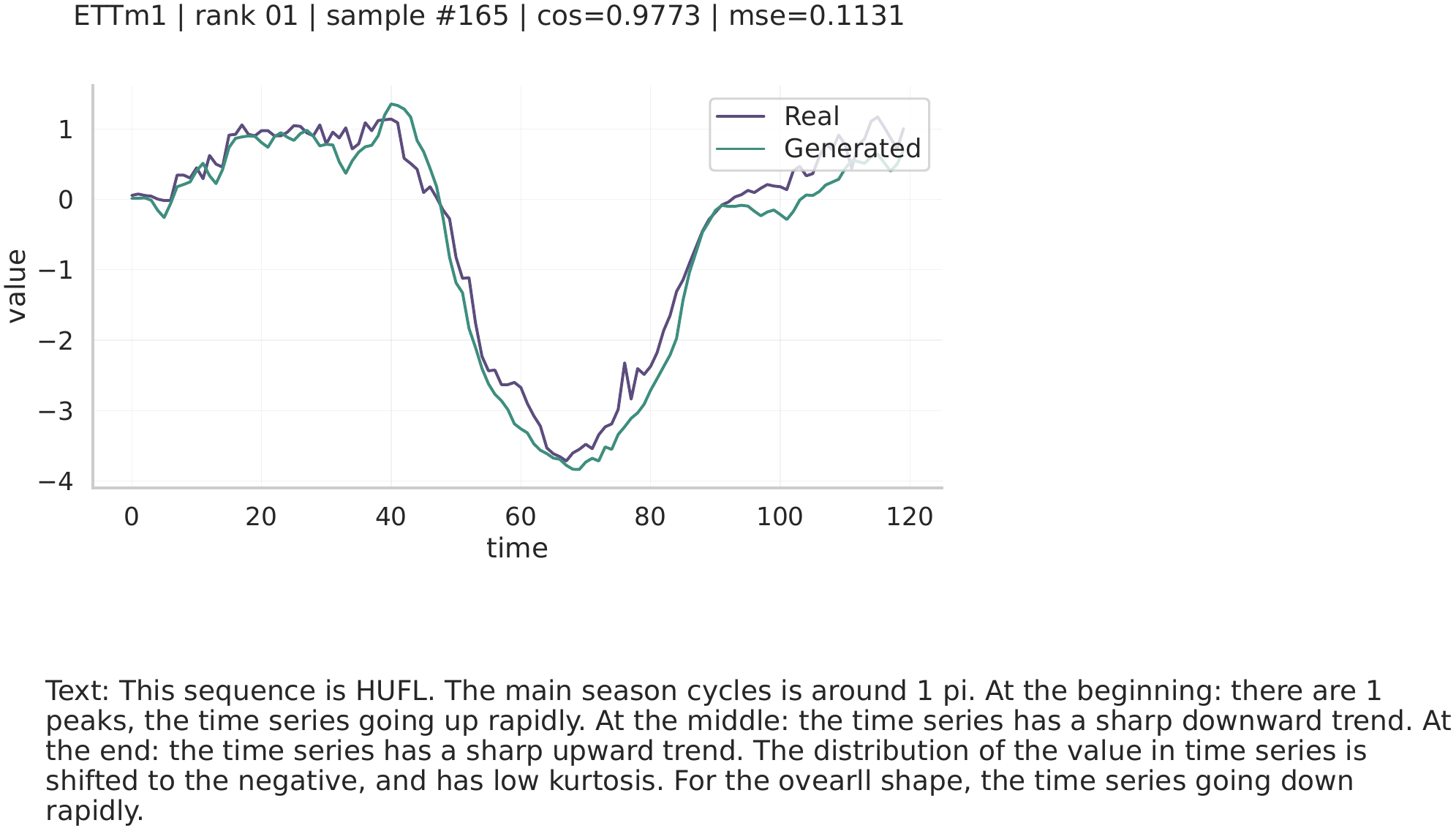}     &
		\includegraphics[width=0.45\textwidth]{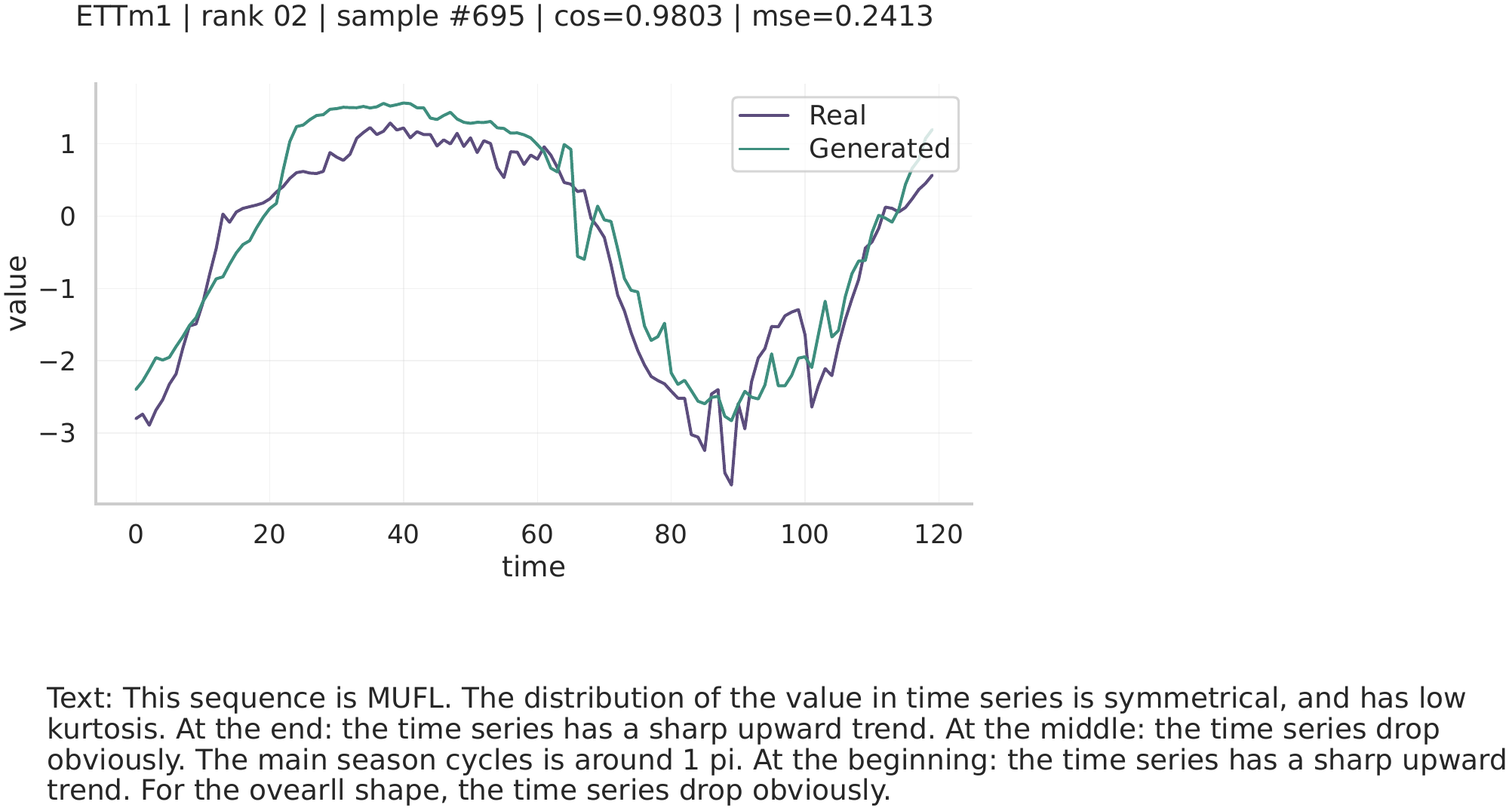}                               \\
		{\small ETTm1 Pair 1}                                                                             & {\small ETTm1 Pair 2}
	\end{tabular}
	\endgroup
	\caption{Representative single-sample real-vs-generated pairs. Each panel overlays real and generated series on the same axes.}
	\label{fig:example-pairs}
\end{figure*}

Figure~\ref{fig:example-pairs} provides real-vs-generated pairs for Synth-M, Weather, Synth-U, and ETTm1. The first ETTm1 pair is also enlarged in Figure~\ref{fig:diagnostic-analysis}(d) for readability. Across these examples, the framework captures global shape, trend, and coarse oscillations while retaining dataset-specific local variation.

\subsection{Transfer and Few-Shot Adaptation Protocols}
\label{app:transfer}
Cross-dataset transfer is not a single setting because datasets may differ in length, variable count, and text vocabulary. We therefore report two protocols.

\paragraph{Strict Zero-Shot Transfer.}
The source-domain tokenizer, retrieval bank, prototype router, and residual flow are kept fixed. The target split supplies only text queries and ground-truth series for evaluation. If source and target shapes differ, the generated source-domain output is converted to the target shape by a deterministic adapter: temporal length is matched by linear interpolation, and the variable dimension is matched by channel selection or replication. This adapter has no trainable parameters and uses no target labels.

\paragraph{Few-Shot Adaptation.}
The target-shaped model is initialized from all compatible tensors in the source checkpoint, and remaining shape-specific tensors are newly initialized. We then train on a small subset of target training pairs and build the retrieval bank from the same subset. Unless otherwise specified, the tokenizer decoder and residual flow are updated, while the text and alignment encoders are frozen. This setting measures how quickly the route--retrieve--refine decomposition can re-localize to a new target distribution.

\begin{figure}[t]
	\centering
	\includegraphics[width=\columnwidth]{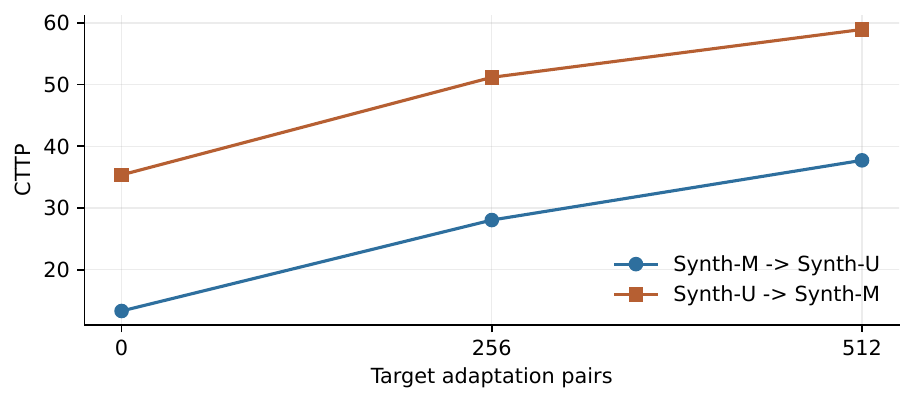}
	\caption{Observed CTTP improvement from strict zero-shot transfer to few-shot adaptation.}
	\label{fig:transfer-fewshot}

	\vspace{0.5\baselineskip}
	\centering
	\small
	\resizebox{0.9\columnwidth}{!}{
		\begin{tabular}{lccc}
			\toprule
			Variant                & FID $\downarrow$ & JFTSD $\downarrow$ & CTTP $\uparrow$ \\
			\midrule
			Default                & \textbf{4.91}    & \textbf{15.22}     & 61.13           \\
			Top-$R{=}1$ families   & 5.43             & 16.02              & 60.48           \\
			Top-$R{=}4$ families   & 5.06             & 15.54              & \textbf{61.20}  \\
			Top-$K{=}4$ neighbors  & 5.28             & 15.78              & 60.73           \\
			Top-$K{=}16$ neighbors & 5.17             & 15.66              & 61.08           \\
			No family seed blend   & 5.22             & 15.69              & 60.84           \\
			Stronger family blend  & 5.31             & 15.81              & 60.92           \\
			\bottomrule
		\end{tabular}
	}
	\captionof{table}{Sensitivity to routing and retrieval hyperparameters.}
	\label{tab:hyper-sensitivity}
\end{figure}

Figure~\ref{fig:transfer-fewshot} shows that strict zero-shot provides a source-only reference point, while a compact target bank improves CTTP by giving routing and retrieval a target-domain anchor. Increasing the bank from 256 to 512 target examples gives an additional gain, consistent with the prototype-bias term in Appendix~\ref{app:transfer-theory}. We use the target test split for all points and never insert test queries or test series into the retrieval bank.

\subsection{Why Transfer Can Work}
\label{app:transfer-theory}
This section gives a transfer-bound interpretation of the route--retrieve--refine design. It identifies conditions for effective transfer: the source and target domains should share a reusable residual-generation rule after semantic localization, and the target few-shot bank should reduce prototype bias so that the residual flow operates as a correction model.

Let $d\in\{S,T\}$ denote the source or target domain. For a text query $c$, let $\mathcal{R}_{d}(c)$ be the retrieval evidence produced in domain $d$, including routed families and neighbors, and let
\[
	e_d=(c,\mathcal{R}_{d}(c))
\]
be the full evidence available to the residual generator. Let $z_d$ be the target latent code and let $p_d(e_d)$ be the routed prototype latent. The residual that the flow must learn is
\[
	r_d=z_d-p_d(e_d)
\]
A residual generator $f_{\theta}$ predicts a correction. Writing $\hat{z}_d=p_d(e_d)+f_{\theta}(e_d)$, its latent risk on domain $d$ is
\begin{equation}
	\begin{aligned}
		\mathcal{E}_{d}(f_{\theta},p_d)
		 & =
		\mathbb{E}_{d}\big\|\hat{z}_d-z_d\big\|_2^2 \\
		 & =
		\mathbb{E}_{d}\big\|f_{\theta}(e_d)-r_d\big\|_2^2
	\end{aligned}
	\label{eq:transfer-risk}
\end{equation}

\begin{table}[!t]
	\centering
	\small
	\resizebox{\columnwidth}{!}{
		\begin{tabular}{lccc}
			\toprule
			Protocol         & Target train pairs & Source weights          & Trainable parts \\
			\midrule
			Strict zero-shot & 0                  & Fixed full source model & None            \\
			Few-shot-256     & 256                & Compatible tensors      & Tokenizer/flow  \\
			Few-shot-512     & 512                & Compatible tensors      & Tokenizer/flow  \\
			\bottomrule
		\end{tabular}
	}
	\caption{Transfer protocol summary.}
	\label{tab:transfer-protocol}
\end{table}

Define the domain-specific optimal residual map
\[
	m_d(e)=\mathbb{E}_{d}[r_d\mid e_d=e]
\]
and the irreducible residual variance
\[
	\nu_d=\mathbb{E}_{d}\!\left[\operatorname{tr}\operatorname{Var}(r_d\mid e_d)\right]
\]
The following proposition separates target error into four terms: target residual uncertainty, source fitting error, distribution shift, and residual-map shift.

\begin{proposition}[Residual transfer bound]
	Assume that the source-trained residual generator $f_S$ belongs to a function class $\mathcal{F}$ and has source approximation error
	\[
		\epsilon_S=\mathbb{E}_{S}\|f_S(e_S)-m_S(e_S)\|_2^2
	\]
	Let $\ell_S(f,e)=\|f(e)-m_S(e)\|_2^2$. The source-to-target discrepancy for this squared residual loss is
	\[
		\operatorname{disc}_{S,T}
		=
		\sup_{f\in\mathcal{F}}
		\left|
		\mathbb{E}_{T}\ell_S(f,e_T)
		-
		\mathbb{E}_{S}\ell_S(f,e_S)
		\right|,
	\]
	where $m_S$ is evaluated in the shared evidence space. Let
	\[
		\delta_{S,T}
		=
		\mathbb{E}_{T}\|m_S(e_T)-m_T(e_T)\|_2^2
	\]
	measure how much the optimal residual rule changes after routing and retrieval. Then
	\begin{equation}
		\mathcal{E}_{T}(f_S,p_T)
		\le
		\nu_T
		+
		2\epsilon_S
		+
		2\operatorname{disc}_{S,T}
		+
		2\delta_{S,T}
		\label{eq:transfer-bound}
	\end{equation}
\end{proposition}

\paragraph{Proof.}
By the conditional bias--variance decomposition applied to the residual $r_T$,
\[
	\mathcal{E}_{T}(f_S,p_T)
	=
	\nu_T
	+
	\mathbb{E}_{T}\|f_S(e_T)-m_T(e_T)\|_2^2
\]
Add and subtract $m_S(e_T)$ and use $(a+b)^2\le 2a^2+2b^2$:
\[
	\mathbb{E}_{T}\|f_S-m_T\|_2^2
	\le
	2\mathbb{E}_{T}\|f_S-m_S\|_2^2
	+
	2\mathbb{E}_{T}\|m_S-m_T\|_2^2
\]
The second term is $2\delta_{S,T}$; the first follows from $\operatorname{disc}_{S,T}$:
\[
	\mathbb{E}_{T}\|f_S-m_S\|_2^2
	\le
	\mathbb{E}_{S}\|f_S-m_S\|_2^2
	+
	\operatorname{disc}_{S,T}
	=
	\epsilon_S+\operatorname{disc}_{S,T}
\]
Substituting these two inequalities yields Eq.~\eqref{eq:transfer-bound}.

\setcounter{topnumber}{1}
\setcounter{totalnumber}{1}

\begin{figure}[t]
	\centering
	\includegraphics[width=\columnwidth]{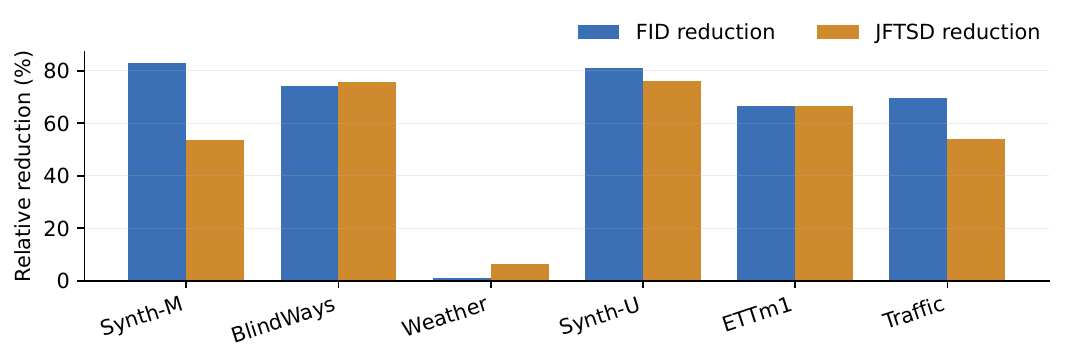}
	\caption{Relative FID/JFTSD reduction over VerbalTS under the plain-inference main setting.}
	\label{fig:relative-fidelity-gain}

	\vspace{0.5\baselineskip}
	\centering
	\small
	\resizebox{0.75\columnwidth}{!}{
		\begin{tabular}{lccc}
			\toprule
			Bank fraction & FID $\downarrow$ & JFTSD $\downarrow$ & CTTP $\uparrow$ \\
			\midrule
			25\%          & 7.86             & 17.92              & 58.70           \\
			50\%          & 6.10             & 16.60              & 60.18           \\
			75\%          & 5.32             & 15.71              & 60.83           \\
			100\%         & \textbf{4.91}    & \textbf{15.22}     & \textbf{61.13}  \\
			\bottomrule
		\end{tabular}
	}
	\captionof{table}{Effect of retrieval-bank size.}
	\label{tab:bank-size}
\end{figure}

\noindent\begin{minipage}{\columnwidth}
	Eq.~\eqref{eq:transfer-bound} explains why the decomposition is transfer-friendly. A direct text-conditioned generator must transfer the full conditional map from text to waveform. In contrast, \method\ transfers the residual rule after a target-specific prototype has been supplied. The bound becomes favorable when: (1) the target prototype localizes the query and reduces $\nu_T$; (2) the source flow provides an accurate residual rule, yielding small $\epsilon_S$; (3) routing yields compatible evidence representations across domains; and (4) the optimal residual correction remains similar, giving small $\delta_{S,T}$.
\end{minipage}
\par

The role of few-shot target examples is to reduce the first and fourth terms. Let $\bar{z}_{T}(e)=\mathbb{E}_{T}[z_T\mid e_T=e]$ be the target conditional mean in latent space, and let $p_T^{(n)}$ be the prototype built from $n$ target examples. The residual-energy decomposition in Eq.~\eqref{eq:decomp} gives
\begin{equation}
	\begin{aligned}
		 & \mathbb{E}_{T}\|z_T-p_T^{(n)}(e_T)\|_2^2 \\
		 & \quad =
		\mathbb{E}_{T}\!\left[\operatorname{tr}\operatorname{Var}(z_T\mid e_T)\right]
		\\
		 & \qquad +
		\mathbb{E}_{T}\|\bar{z}_{T}(e_T)-p_T^{(n)}(e_T)\|_2^2
	\end{aligned}
	\label{eq:target-prototype-error}
\end{equation}

\begin{figure}[t]
	\centering
	\includegraphics[width=\columnwidth]{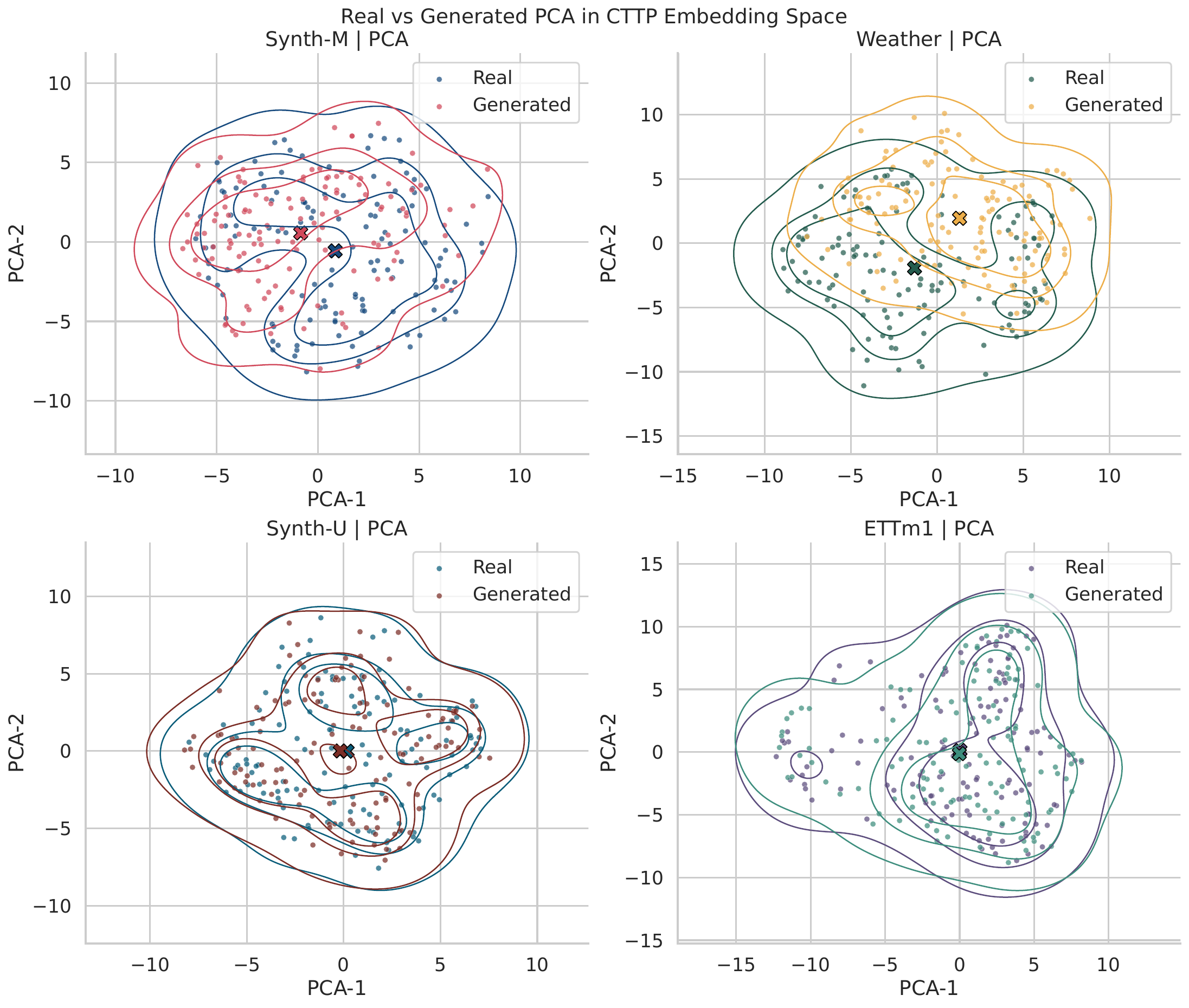}
	\caption{PCA projections of real and generated samples in the CTTP embedding space.}
	\label{fig:app-generated-pca}

	\vspace{0.5\baselineskip}
	\centering
	\small
	\resizebox{0.9\columnwidth}{!}{
		\begin{tabular}{lc}
			\toprule
			Start/output set              & Nearest-target L2 $\downarrow$ \\
			\midrule
			Random latent start           & 37.03                          \\
			Retrieved prototype           & \textbf{24.89}                 \\
			Random-start generated output & 39.51                          \\
			\method\ output               & 34.56                          \\
			\bottomrule
		\end{tabular}
	}
	\captionof{table}{VQ-VAE latent-space localization on Synth-M. Lower L2 indicates closer support to held-out target latents.}
	\label{tab:latent-localization}
\end{figure}

If the routed retrieval embedding has effective dimension $d_{\mathrm{eff}}$ and the target conditional latent mean is $L$-Lipschitz within each routed family, a target bank whose covering radius is $\rho_n$ satisfies
\[
	\mathbb{E}_{T}\|\bar{z}_{T}(e_T)-p_T^{(n)}(e_T)\|_2^2
	\le
	L^2\rho_n^2+\epsilon_{\mathrm{agg}},
\]
where $\epsilon_{\mathrm{agg}}$ is the aggregation error from finite-$K$ retrieval and prototype blending. For standard compact supports, $\rho_n$ decreases on the order of $(\log n/n)^{1/d_{\mathrm{eff}}}$ up to constants. Routing is important here because it reduces the local effective dimension: instead of covering the whole target distribution, the bank focuses on the routed semantic neighborhoods used by the query. Consequently, a compact target bank can sharply reduce prototype bias, which lowers the residual energy that the transferred flow must correct.

Finally, if the decoder $D_T$ used in the target domain is $L_D$-Lipschitz on the relevant latent region and has reconstruction error $\epsilon_{\mathrm{dec}}$, the raw-series error is controlled by
\[
	\mathbb{E}_{T}\|D_T(p_T+f_{\theta})-x_T\|_2^2
	\le
	2L_D^2\mathcal{E}_{T}(f_{\theta},p_T)+2\epsilon_{\mathrm{dec}}
\]
Thus, transfer quality depends on the same quantities emphasized by the architecture: a stable tokenizer/decoder, a target-local retrieval bank, and a residual flow whose correction rule is shared after semantic localization. This formalizes the empirical pattern that source-only transfer reflects cross-domain compatibility, while few-shot adaptation can rapidly improve once target-domain prototypes are available.

\begin{figure}[t]
	\centering
	\includegraphics[width=\columnwidth]{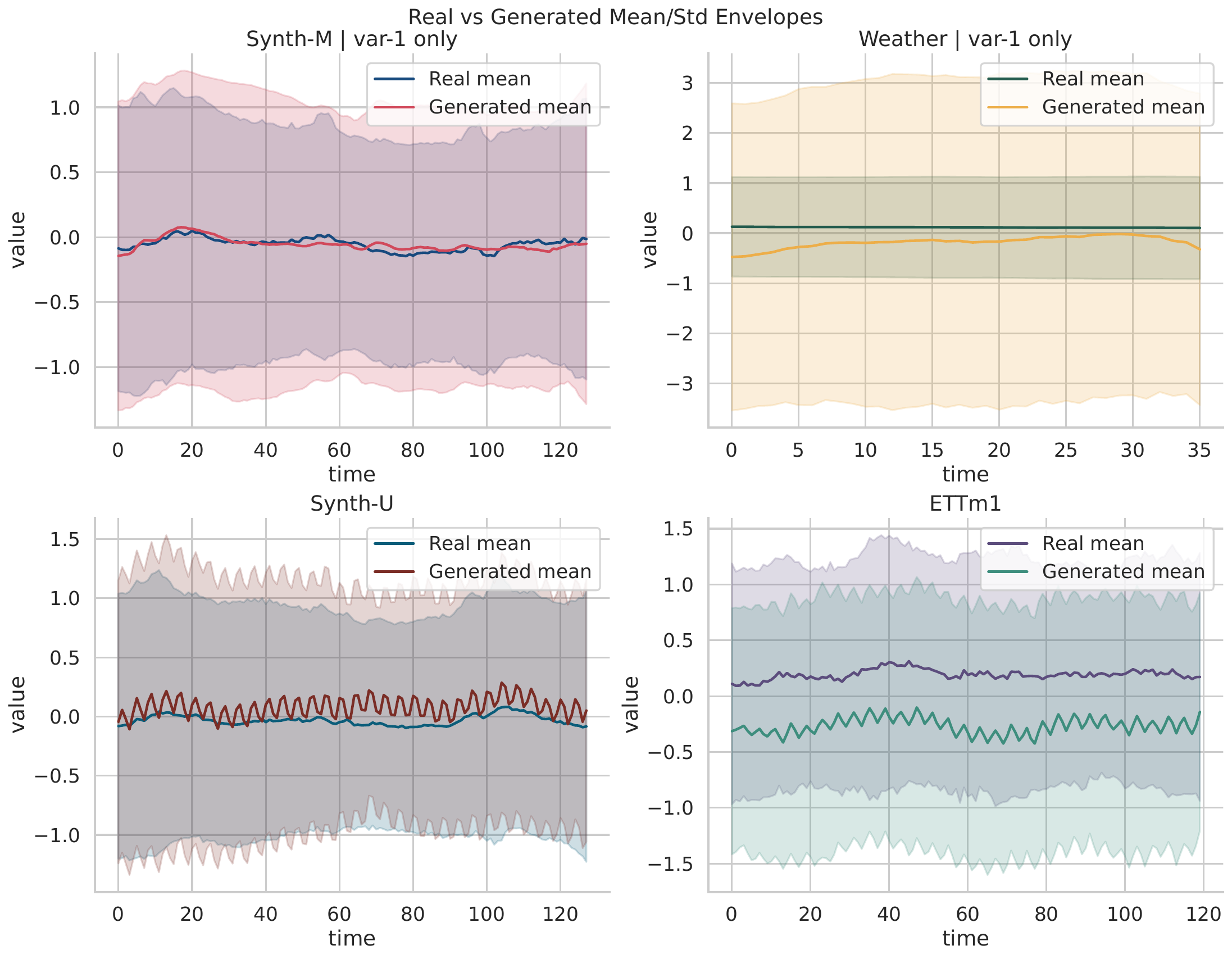}
	\caption{Mean and standard-deviation comparison between real and generated samples.}
	\label{fig:app-mean-std}
\end{figure}

\subsection{Additional Robustness Checks}
\label{app:robustness}
This section reports sanity checks that address common concerns about retrieval-augmented generation: sensitivity to routing hyperparameters and dependence on the retrieval-bank size. All checks use Synth-M unless otherwise stated.

Figure~\ref{fig:relative-fidelity-gain} summarizes the fidelity-oriented advantage in the main benchmark tables. The largest gains appear on Synth-M, Synth-U, ETTm1, Traffic, and BlindWays, while Weather shows a narrower margin because the baseline is strong.

Table~\ref{tab:hyper-sensitivity} shows that the method is not tied to a single narrow routing configuration. Moderate changes in the number of routed families, retrieved neighbors, and family-seed blending preserve the same qualitative behavior: fidelity remains strong, while CTTP varies only mildly.

Table~\ref{tab:bank-size} quantifies how repository density affects generation. Performance improves as the bank becomes denser, and reduced banks still retain a clear fidelity advantage. This suggests that retrieval supplies a useful latent initialization rather than serving as a memorization table.

\begin{figure}[t]
	\centering
	\includegraphics[width=\columnwidth]{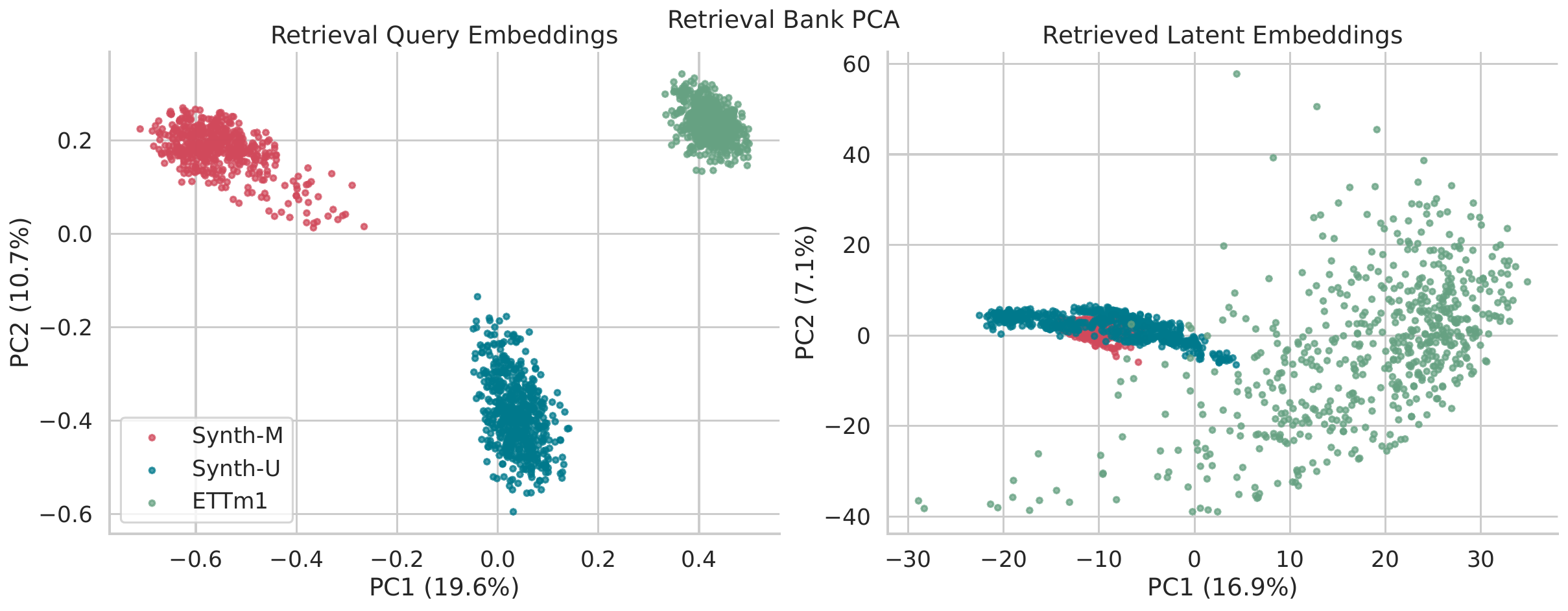}
	\caption{PCA of retrieval queries and retrieved latents.}
	\label{fig:app-retrieval-pca}
\end{figure}

\subsection{Additional Embedding and Moment Diagnostics}
\label{app:diagnostics}
The main paper reports the t-SNE projection and retrieval-similarity distributions. We provide three additional diagnostics here to make the distributional behavior easier to inspect. Figure~\ref{fig:app-generated-pca} shows that real and generated CTTP embeddings occupy substantially overlapping regions, with the closest contour agreement on Synth-U and ETTm1 and a broader shift on Weather. This agrees with the dataset-level alignment differences observed in the main diagnostics.

Figure~\ref{fig:app-mean-std} compares temporal means and standard-deviation envelopes. The generated series reproduce the principal scale and variability patterns across datasets. The synthetic datasets show the closest mean tracking, while Weather and ETTm1 exhibit larger level shifts under more heterogeneous real-world dynamics. Figure~\ref{fig:app-retrieval-pca} further shows that retrieval queries form domain-specific groups and that their retrieved latents retain distinct domain geometry, supporting routing to local prototypes rather than a global search bank.

We also include a VQ-VAE latent-space check in Table~\ref{tab:latent-localization}, which compares each start/output set with the held-out target latents on Synth-M. The table uses nearest-neighbor L2 distance in the learned tokenizer space. It is not an exact reconstruction metric, but a sanity check of whether samples remain close to the held-out latent support.

Table~\ref{tab:latent-localization} supports the role of retrieval as latent localization: the retrieved prototype is substantially closer to the held-out latent support than a random latent start, and the final \method\ output remains closer to this support than random-start generation. This complements the CTTP-space diagnostics by checking the tokenizer latent space directly.

Together, these plots complement FID/JFTSD: the PCA panels visualize support overlap, the moment envelopes expose amplitude and variance behavior, and retrieval-bank PCA inspects the pre-refinement structure.

\subsection{Derivation of the Residual-Energy Decomposition}

The derivation has two parts: the bias--variance decomposition of Eq.~\eqref{eq:decomp} and the grounding condition of Eq.~\eqref{eq:grounding-condition}. Write $m=\mathbb{E}[z_{\text{target}}\mid\mathcal{R}_q]$ for the evidence-conditioned target mean, and recall that $z_{\text{proto}}$ is a function of $\mathcal{R}_q$.

\paragraph{(i) Bias--Variance Decomposition.}
Add and subtract $m$:
\begin{equation}
	\begin{aligned}
		\mathbb{E}\|z_{\text{target}}-z_{\text{proto}}\|_2^2
		={} & \mathbb{E}\|z_{\text{target}}-m\|_2^2
		+\mathbb{E}\|m-z_{\text{proto}}\|_2^2                                            \\
		    & +2\,\mathbb{E}\big[(z_{\text{target}}-m)^{\!\top}(m-z_{\text{proto}})\big]
	\end{aligned}
	\label{eq:app-expand}
\end{equation}
Conditioning on $\mathcal{R}_q$, $m-z_{\text{proto}}$ is $\mathcal{R}_q$-measurable and $\mathbb{E}[z_{\text{target}}-m\mid\mathcal{R}_q]=0$, so the tower property gives
\begin{equation}
	\begin{aligned}
		 & \mathbb{E}\big[(z_{\text{target}}-m)^{\!\top}(m-z_{\text{proto}})\big]                                                        \\
		 & \quad=\mathbb{E}\Big[(m-z_{\text{proto}})^{\!\top}\,\underbrace{\mathbb{E}[z_{\text{target}}-m\mid\mathcal{R}_q]}_{=\,0}\Big]
		=0
	\end{aligned}
\end{equation}
For the first term of Eq.~\eqref{eq:app-expand}, the tower property gives
\begin{equation}
	\begin{aligned}
		\mathbb{E}\|z_{\text{target}}-m\|_2^2
		 & =\mathbb{E}\big[\mathbb{E}[\|z_{\text{target}}-m\|_2^2\mid\mathcal{R}_q]\big]                \\
		 & =\mathbb{E}\big[\operatorname{tr}\operatorname{Var}(z_{\text{target}}\mid\mathcal{R}_q)\big]
	\end{aligned}
\end{equation}
Substituting both into Eq.~\eqref{eq:app-expand} yields Eq.~\eqref{eq:decomp}.

\paragraph{(ii) Grounding Condition.}
Let $z_0$ be sampled from a prior independent of $z_{\text{target}}$ and $\mathcal{R}_q$. Then
\begin{equation}
	\begin{aligned}
		\mathbb{E}\|z_{\text{target}}-z_0\|_2^2
		={} & \operatorname{tr}\operatorname{Var}(z_{\text{target}})+\big\|\mathbb{E}[z_{\text{target}}]-\mathbb{E}[z_0]\big\|_2^2 \\
		    & +\operatorname{tr}\operatorname{Var}(z_0)
		\;\ge\;\operatorname{tr}\operatorname{Var}(z_{\text{target}}),
	\end{aligned}
\end{equation}
with equality for the deterministic choice $z_0=\mathbb{E}[z_{\text{target}}]$. Thus, the best evidence-independent start has cost $\operatorname{tr}\operatorname{Var}(z_{\text{target}})$. By the law of total variance,
\begin{equation}
	\operatorname{tr}\operatorname{Var}(z_{\text{target}})
	=\mathbb{E}\big[\operatorname{tr}\operatorname{Var}(z_{\text{target}}\mid\mathcal{R}_q)\big]
	+\operatorname{tr}\operatorname{Var}(m)
	\label{eq:app-totvar}
\end{equation}
Subtracting Eq.~\eqref{eq:app-totvar} from Eq.~\eqref{eq:decomp}, the irreducible terms cancel and
\begin{equation}
	\begin{aligned}
		 & \mathbb{E}\|z_{\text{target}}-z_{\text{proto}}\|_2^2-\operatorname{tr}\operatorname{Var}(z_{\text{target}}) \\
		 & \quad=\mathbb{E}\|m-z_{\text{proto}}\|_2^2-\operatorname{tr}\operatorname{Var}(m)
	\end{aligned}
\end{equation}
The left-hand side is $\le 0$ if and only if
\begin{equation}
	\mathbb{E}\|m-z_{\text{proto}}\|_2^2\le\operatorname{tr}\operatorname{Var}(m),
	\label{eq:grounding-condition}
\end{equation}
i.e.\ the prototype bias does not exceed the explained variance.

\end{document}